\documentclass[11pt]{article}

\usepackage[final]{acl}
\makeatletter
\newcommand{\coderepo}{\ifacl@anonymize\url{https://anonymous.4open.science/r/token-abstention-training-3925/}\else\url{https://github.com/JDevasier/token-abstention-training}\fi}
\makeatother

\usepackage{times}
\usepackage{latexsym}
\usepackage[T1]{fontenc}
\usepackage{microtype}
\usepackage[scaled=0.90]{inconsolata}
\usepackage{graphicx}
\usepackage{booktabs}
\usepackage{colortbl}
\usepackage{amsmath}
\usepackage{amssymb}
\usepackage{multirow}
\usepackage{array}
\usepackage{enumitem}

\definecolor{rowtint}{HTML}{EEF5FA}

\definecolor{toknullbg}{HTML}{E6F2FA}
\definecolor{toknullfg}{HTML}{005282}
\definecolor{tokmaskbg}{HTML}{ECEFF3}
\definecolor{tokmaskfg}{HTML}{334155}
\definecolor{tokexpbg}{HTML}{E6F5F0}
\definecolor{tokexpfg}{HTML}{00684C}
\definecolor{tokdelbg}{HTML}{FCEEE6}
\definecolor{tokdelfg}{HTML}{A44000}
\definecolor{tokmiscbg}{HTML}{F1EDF7}
\definecolor{tokmiscfg}{HTML}{4F3B78}

\DeclareRobustCommand{\tokbox}[3]{%
  \begingroup\setlength{\fboxsep}{0.9pt}%
  \colorbox{#1}{\textcolor{#2}{\textup{\ttfamily #3}}}%
  \endgroup}
\DeclareRobustCommand{\nulltok}{\tokbox{toknullbg}{toknullfg}{<|null|>}}
\DeclareRobustCommand{\masktok}{\tokbox{tokmaskbg}{tokmaskfg}{[MASK]}}
\DeclareRobustCommand{\maskshort}{\tokbox{tokmaskbg}{tokmaskfg}{[M]}}
\DeclareRobustCommand{\expandtok}{\tokbox{tokexpbg}{tokexpfg}{<expand>}}
\DeclareRobustCommand{\deletetok}{\tokbox{tokdelbg}{tokdelfg}{<delete>}}
\DeclareRobustCommand{\eostok}{\tokbox{tokmiscbg}{tokmiscfg}{EOS}}
\DeclareRobustCommand{\padtok}{\tokbox{tokmiscbg}{tokmiscfg}{PAD}}
\DeclareRobustCommand{\voidtok}{\tokbox{tokmiscbg}{tokmiscfg}{[VOID]}}

\newcommand{\method}{TAT}
\newcommand{\best}[1]{\textbf{#1}}
\newcommand{\second}[1]{\underline{#1}}

\title{Teaching Masked Diffusion Language Models to Say Nothing}

\author{
  Jacob Devasier \\
  University of Texas at Arlington \\
  jacob.devasier@mavs.uta.edu
}

\begin{document}
\maketitle

\begin{abstract}
Masked diffusion language models (MDLMs) must fill every supplied mask position, even when the target text does not require every position to be filled.
Without the ability to abstain from filling unnecessary positions, MDLMs fail almost completely at structured template infilling.
Recent work addresses variable-length generation via special \expandtok{} and \deletetok{} tokens to resize the sequence, but dynamic resizing requires sequential edits and struggles when many sparse slots must be filled simultaneously.
To address this, we keep the template fixed and introduce \textbf{Token Abstention Training (\method{})}, which teaches MDLMs to fill unused mask positions with a dedicated null token (\nulltok{}).
\method{} achieves 100\% schema compliance while filling entire templates in a single diffusion step, approaching a size-equivalent autoregressive model at $3.8\times$ the throughput.
Out-of-domain and cross-task transfer experiments demonstrate that \method{} generalizes abstention capabilities across tasks and MDLMs.
Code and model are available at \coderepo{}
\end{abstract}

\section{Introduction}
\label{sec:intro}

Most practical applications of large language models require structured outputs that downstream software can reliably parse, typically as JSON records following a predefined schema. Autoregressive language models generate these records one token at a time, including every field name and punctuation mark already specified by the schema. Without constrained generation \citep{dong2025xgrammar}, responses can contain malformed JSON, omit required fields, or invent unexpected keys \citep{lu2025schema}.

\begin{figure}[t]
  \centering
  \includegraphics[width=\columnwidth]{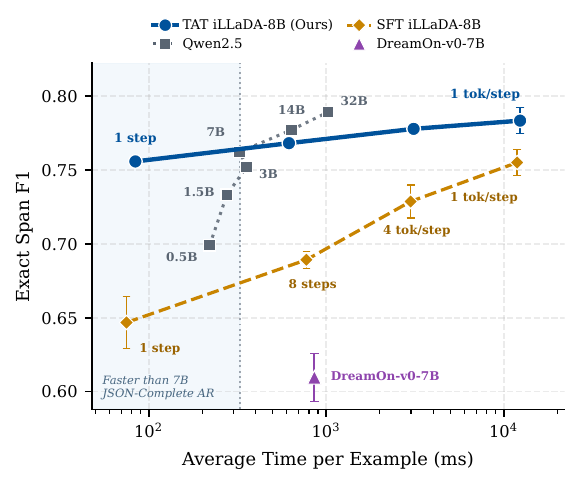}
  \vspace{-24pt}
  \caption{\textbf{Speed-accuracy trade-off on FrameNet~1.7.} Using \method{}, one-step unmasking with iLLaDA-8B approaches a matched Qwen2.5-7B (scaling in gray) model at \textbf{3.8$\times$ the throughput} and significantly outperforms Full-Sequence SFT and DreamOn.}
  \label{fig:speed}
  \vspace{-16pt}
\end{figure}

Masked diffusion language models (MDLMs; \citealp{sahoo2024mdlm,nie2025llada,nie2026illada}) offer a direct alternative via \textbf{template infilling} \mbox{\citep{lee2026template}}: holding the JSON keys and punctuation fixed as visible context while masking the JSON values and decoding them in place. This results in very high schema adherence, producing a reliable method for structured extraction. Despite this structural fit, MDLMs have seen limited real-world adoption because bidirectional denoising cannot reuse a causal key-value (KV) cache, resulting in much slower decoding throughput. Unmasking many tokens per step can narrow this gap, but typically incurs a steep drop in quality.

Template infilling also faces a central bottleneck: each value slot requires a predetermined mask budget before decoding. A budget too small is unable to support long output spans, but a budget large enough for long spans leaves unused masks after shorter (or absent) values are finished, resulting in space-filling behavior that causes repetition, hallucinated keys, and spurious fills. Variable-length diffusion methods learn \expandtok{} and \deletetok{} edits to resize the sequence \citep{kim2025flexmdm,dreamon2026}, but each expansion requires additional sequential denoising steps, adding to the throughput struggles that MDLMs already face.

\begin{figure*}[t]
  \centering
  \includegraphics[width=\textwidth]{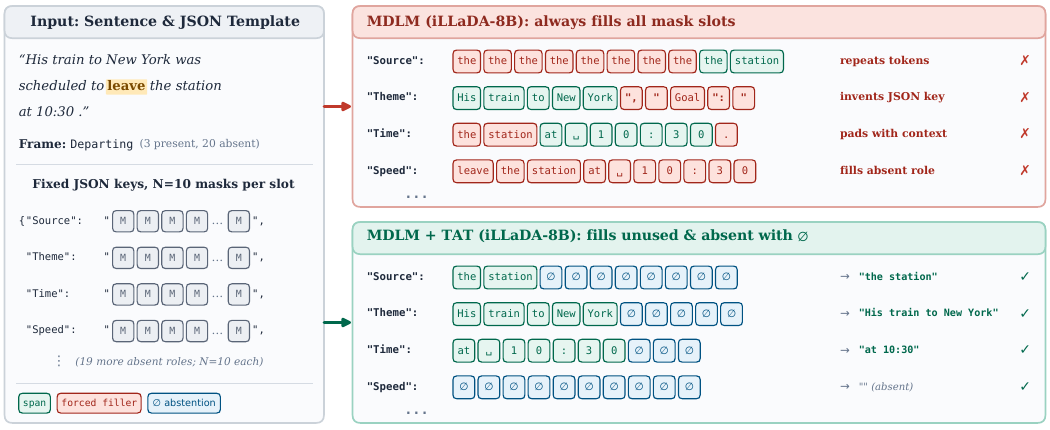}
  \vspace{-16pt}
  \caption{\textbf{Fixed-width JSON-template infilling on a FrameNet~1.7 example.} Holding the schema keys fixed, an off-the-shelf MDLM (\textbf{top}) must fill every masked slot position, inducing repetition, fabricated keys, context padding, and spurious fills on absent roles. With \textbf{\method{}} (\textbf{bottom}), a single forward pass left-aligns each present span and fills unused and absent positions with \nulltok{} ($\varnothing$), which are stripped to recover the JSON output.}
  \label{fig:overview}
\end{figure*}

To enable fast, reliable fixed-template infilling, we introduce \textbf{Token Abstention Training (\method{})}, which teaches MDLMs to fill unused mask positions with a dedicated null token (\nulltok{}). During training, each present value begins at the start of its slot with trailing \nulltok{} padding, while absent fields contain only \nulltok{}. We apply masking and denoising loss strictly inside value slots, keeping the output schema visible during training just as at inference time. Anchoring spans at the first mask token preserves accuracy under parallel decoding and allows unmasking the entire span in a single denoising step. During detokenization, predicted \nulltok{} tokens become empty strings resulting in clean output spans (Figure~\ref{fig:overview}).

Template infilling is particularly well suited to tasks with large, sparse output schemas containing many candidate keys. We center our analysis on FrameNet~1.7 frame-semantic argument identification \citep{baker1998berkeley,das2014frame}, where a model receives a sentence, a highlighted predicate, and its gold frame, and must extract the exact text span for each expressed semantic role (frame element) while leaving unexpressed roles empty. Frame-semantic parsing is a demanding benchmark for structured extraction: roughly 82\% of candidate roles in our evaluation are absent, and generative LLMs have struggled with malformed schemas, hallucinated frame elements, and non-verbatim outputs such as paraphrasing or resolving pronouns instead of copying source spans \citep{devasier2025can}. Oracle controls confirm that an off-the-shelf MDLM (iLLaDA-8B) locates spans well when given gold roles and exact token lengths (0.804 exact span F1); however, when all frame elements are considered and fixed-width slots are used, it fills 97.3\% of absent roles and scores 0.005 F1 even after cleanup. Every training-free variant we tested collapses on abstention and span accuracy, including S$^3$ \citep{xiong2026dllmctrlgen}, which prompts MDLMs to fill unused slots with literal \texttt{<none>} sentinel strings (Table~\ref{tab:zeroshot}). 


On FrameNet~1.7, single-step denoising using iLLaDA-8B with \method{} reaches 100\% structural adherence (improving over 21.2\% for base iLLaDA and 95.6--96.8\% for S$^3$; Table~\ref{tab:structural-adherence}) and 0.756 exact span F1 (Table~\ref{tab:main-ft}), approaching a matched fine-tuned Qwen2.5-7B autoregressive baseline (0.772) at 3.8$\times$ the throughput (Figure~\ref{fig:speed}). With the same fixed-template infilling setup and one-step span decoder, Full-Sequence SFT reaches 0.699 F1. Despite its variable-length decoder, DreamOn SFT only reaches 0.610 F1. Ablations across iLLaDA-8B and LLaDA-8B confirm that each part of \method{} matters: while several supervised baselines learn to leave empty slots blank, placing \nulltok{} strictly at the end of each slot is critical for predicting spans accurately in a single pass (\S\ref{sec:exp-ablation}).

Finally, we test whether learned \nulltok{} abstention transfers to unseen schemas and distinct extraction tasks. On nine unseen factual-claim frames \citep{arslan2020modeling}, FrameNet-trained \method{} maintains 100\% structural adherence and matches the fine-tuned autoregressive baseline (\S\ref{sec:exp-ood}). Without retraining, it also transfers abstention zero-shot to extractive question answering (SQuAD~2.0; \citealp{rajpurkar2018squad}), document-level event argument extraction (WikiEvents; \citealp{li2021document}), and e-commerce product-attribute extraction (WDC-PAVE; \citealp{baumann2024wdcpave}). In the reverse direction, training \method{} solely on non-event QA and product attributes transfers abstention back to unseen FrameNet~1.7 schemas (\S\ref{sec:exp-transfer}).

We make three contributions:
\begin{enumerate}[nosep,leftmargin=*,topsep=2pt]
  \item \textbf{Failure diagnosis:} We isolate how unknown span lengths and absent roles cause MDLMs to collapse on template infilling using oracle controls and training-free baselines (\S\ref{sec:form-diag}).
  \item \textbf{Token Abstention Training (\method{}):} We introduce a lightweight method for single-pass fixed-template infilling with abstention and conduct a comprehensive comparison against autoregressive and diffusion baselines (\S\ref{sec:method}, \S\ref{sec:exp-main}--\ref{sec:exp-gen}).
  \item \textbf{Generalization:} We validate \method{} across two MDLM backbones and show zero-shot transfer to unseen schemas as well as cross-task abstention transfer across QA, event arguments, product attributes, and FrameNet (\S\ref{sec:exp-ood}--\ref{sec:exp-transfer}).
\end{enumerate}

\section{Related Work}
\label{sec:related}

\paragraph{Frame-Semantic Argument Identification.}
Frame-semantic parsing \citep{baker1998berkeley,das2014frame} locates frame-evoking predicates, identifies their semantic frames \citep{jiang2021fido,su2021kgfi}, and extracts spans for each frame's roles (argument identification).
Classic discriminative parsers such as SEMAFOR \citep{das2014frame} and Open-SESAME \mbox{\citep{swayamdipta2017frame}} handle absent roles with an explicit \textsc{null} label.
More recently, \citet{devasier2025can} benchmarked autoregressive LLMs across several output formats, including \textsc{JSON-Existing} (listing only present roles) and \textsc{JSON-Complete} (listing every candidate role), showing that low-rank adaptation (LoRA; \citealp{hu2022lora}) fine-tuning approaches specialized parsers like KAF-SPA \citep{zhang2023kafspa}.
Rather than generating JSON sequentially or diffusing continuous span boundaries \citep{shen2023diffusionner}, we apply discrete text diffusion directly over fixed JSON templates.

\paragraph{Bidirectional vs.\ Block-Causal Diffusion LMs.}
Discrete masked diffusion models \citep{sahoo2024mdlm,nie2025llada} train bidirectional Transformers to unmask tokens in arbitrary order.
Recent models split into block-causal variants (LLaDA~2.0--2.2; \citealp{llada2025two,llada2026twoone,llada2026twotwo}) and fully bidirectional models (LLaDA~1.5, iLLaDA; \citealp{zhu2025llada15,nie2026illada}).
Because block-causal attention hides later role keys from earlier slots, we focus on bidirectional MDLMs, whose pretrained \eostok{} priors apply only at sequence ends.

\paragraph{Variable-Length Diffusion and Blank Tokens.}
Fixed-width limits motivated variable-length models such as FlexMDM \citep{kim2025flexmdm} and DreamOn \citep{dreamon2026}, which use \expandtok{}/\deletetok{} edits to resize sequences. On the blank-token side, VoidPadding \citep{liu2026voidpadding} separates a \voidtok{} token from \eostok{} during pretraining, echoing CTC blank tokens \citep{graves2006ctc} and parallel masked decoding \citep{ghazvininejad2019maskpredict,saharia2020imputer}, while \citet{wang2026graphllada} study premature commitment in fine-tuned LLaDA.
Unlike pretraining-stage padding or parallel extraction via masked templates \citep{wang2026pip} and CTC \citep{perek2026fill}, \method{} trains lightweight left-aligned abstention.

\paragraph{Constrained Decoding and Schema Scaffolding.}
On the training-free side, constrained diffusion decoders such as DINGO \citep{suresh2025dingo} and \citet{mundler2026constrained} enforce regex or context-free grammar syntax during multi-step unmasking, orthogonal to learning fixed-slot abstention and one-pass alignment. Closest to our setting, Self-adaptive Schema Scaffolding (S$^3$; \citealp{xiong2026dllmctrlgen}) pre-populates JSON keys and prompts an off-the-shelf MDLM to fill absent fields with repeatable literal \texttt{<none>} strings. Yet \texttt{<none>} prompting collapses on sparse roles and single-slot unanswerable QA (\S\ref{sec:form-diag}, \S\ref{sec:exp-transfer}), motivating explicit single-token abstention with left-aligned spans.

\section{Problem Setup and Zero-Shot Failures}
\label{sec:formulation}

\subsection{JSON-Template Infilling and Metrics}
\label{sec:form-setup}

Structured template infilling applies to any task whose outputs must be parsed reliably downstream. Given an input $x$ and a task-specific JSON schema with keys $k_1, \dots, k_K$, we construct a JSON template whose keys, quotes, and punctuation remain fixed context while reserving $N$ masked tokens (\maskshort{}) inside each value slot:
\begin{equation*}
  \resizebox{\linewidth}{!}{$\texttt{\{"}k_1\texttt{": "} \underbrace{\text{\maskshort}\cdots\text{\maskshort}}_{N} \texttt{", \dots, "}k_K\texttt{": "} \underbrace{\text{\maskshort}\cdots\text{\maskshort}}_{N} \texttt{"\}}$}
\end{equation*}
The schema adapts to the target task (for example, a single \texttt{"answer"} slot for extractive QA or ontology roles for event extraction), and an empty value denotes an absent field.

For our primary evaluation on FrameNet~1.7 argument identification, the input is a sentence $x$, a highlighted predicate, and its gold frame with role definitions. Following the \textsc{JSON-Complete} format of \citet{devasier2025can}, we place all frame elements (FEs) of the gold frame in alphabetical key order (avoiding any presence-order leak or bias toward core FEs) and mask only the quoted value slots while keeping all keys fixed (Figure~\ref{fig:overview}).

\paragraph{Decoding and Evaluation Metrics.}
We read each frame element's value directly from its slot and omit empty values, discarding tokens from the first \eostok{}/\padtok{} onward for zero-shot stopping and stripping \nulltok{} tokens for \method{}.
Following \citet{devasier2025can}, our primary metric is micro-averaged \textbf{exact span F1} on lowercased, whitespace-normalized \texttt{(role, text)} pairs.
We also report micro-averaged \textbf{partial F1}, awarding each predicted role proportional token-overlap credit against its gold span to capture boundary accuracy and confirm that zero-shot failures are not merely strict boundary errors.
To separate role detection from boundary accuracy (\S\ref{sec:exp-ablation}--\ref{sec:exp-gen}), we also track \textbf{absent-role false positive rate (FPR)}, \textbf{present-role recall} (fraction of present roles receiving any non-empty span), and \textbf{conditional exact match} (exact accuracy among detected roles).

\subsection{Zero-Shot Extraction and Abstention}
\label{sec:form-diag}

\begin{table}[!t]
  \centering
  \resizebox{\linewidth}{!}{%
  \begin{tabular}{@{}lccc@{}}
    \toprule
    \textbf{Setting} & \textbf{Exact F1 $\uparrow$} & \textbf{Partial F1 $\uparrow$} & \textbf{FPR $\downarrow$} \\
    \midrule
    iLLaDA-8B (oracle FEs + len.) & \best{0.804} & \best{0.857} & --- \\
    iLLaDA-8B (oracle FEs)\textsuperscript{*} & 0.365 & 0.566 & --- \\
    \midrule
    iLLaDA-8B\textsuperscript{*} & 0.005 & 0.042 & 97.3\% \\
    \quad contiguous-span decoding & 0.003 & 0.074 & 100.0\% \\
    \quad unquoted JSON\textsuperscript{*} & 0.007 & 0.021 & 53.3\% \\
    \quad S$^3$ (\citealp{xiong2026dllmctrlgen})\textsuperscript{*} & 0.007 & 0.049 & 41.2\% \\
    \quad length heuristic\textsuperscript{*} & 0.076 & 0.133 & 97.0\% \\
    DreamOn-v0-7B (\deletetok{}) & 0.059 & 0.123 & 100.0\% \\
    \bottomrule
  \end{tabular}%
  }
  \caption{\textbf{Zero-shot diffusion baselines on FrameNet~1.7} ($n{=}500$). * After best-effort cleanup. Raw scores, 95\% CIs, and more details in Table~\ref{tab:app-zs-ci}.}
  \label{tab:zeroshot}
\end{table}

\paragraph{Baseline configurations.}
Table~\ref{tab:zeroshot} evaluates zero-shot diffusion models on 500 FrameNet~1.7 test examples, contrasting two oracle controls against the full-inventory \textsc{JSON-Complete} setting. Unless noted, zero-shot iLLaDA runs use quoted slots with 8 unmasking steps at buffer size $N{=}10$. We compare five training-free abstention and decoding variants: (i)~contiguous-span decoding restricting outputs to verbatim source spans (\S\ref{sec:method-align}), (ii)~unquoted JSON allowing the model to emit quotes and bare \texttt{null} or whitespace, (iii)~S$^3$ \citep{xiong2026dllmctrlgen} prompting for repeatable literal \texttt{<none>} strings at its default $N{=}16$ and 16 unmasking steps with top-$k$ confidence remasking, (iv)~a frequency-based length heuristic setting each slot's buffer to that role's training-set median token length, and (v)~DreamOn's variable-length \deletetok{} decoding initialized with two masks per slot. \textbf{Best-effort cleanup} truncates each decoded value at the first quote, brace, newline, or backtick and strips \texttt{<none>} and other null-like placeholder strings.

\paragraph{Unknown lengths alone hurt extraction.}
When given gold roles and exact gold lengths, zero-shot iLLaDA locates spans reliably at 0.804 exact F1 (Table~\ref{tab:zeroshot}). Replacing exact lengths with fixed-width slots drops raw exact F1 to 0.008 as models close quotes early and emit extraneous JSON in the remaining masks. Cleanup recovers 0.365 exact F1, and LLaDA-8B drops similarly (Table~\ref{tab:app-zs-ci}).

\paragraph{Absent roles cause total collapse.}
Over the full candidate role inventory, every training-free mechanism collapses (Table~\ref{tab:zeroshot}). Standard quoted decoding fills 97.3\% of the 3,961 absent roles even after cleanup, and neither contiguous-span constraints nor DreamOn's \deletetok{} edits prevent 100\% false fills. Unquoted decoding lowers absent-role FPR to 53.3\% but still fails on unused slots (0.007 exact F1). Under S$^3$, prompting with repeatable \texttt{<none>} lowers FPR to 41.2\% yet reaches only 0.007 exact F1 after cleanup. The length heuristic, LLaDA-8B, and official LLaDA-1.5 S$^3$ (0/3,961 pure \texttt{<none>} slots) fail similarly (Table~\ref{tab:app-zs-ci}).

\paragraph{Why training-free abstention fails.}
In MDLM pretraining, \eostok{} terminates only full sequences, never interior quoted slots, leaving every mask with a prior to emit text or fabricated keys (Figure~\ref{fig:overview}). Prompted multi-token sentinels like \texttt{<none>} likewise break down on sparse schemas, emitting partial fragments or copying text across slots. Reliable fixed-template infilling therefore requires training a single dedicated abstention token.

\section{Token Abstention Training (\method{})}
\label{sec:method}

\textbf{Token Abstention Training (\method{})} (Figure~\ref{fig:overview}) teaches an MDLM to extract spans and leave empty fields blank across a fixed JSON template in three simple parts: trailing-padding targets (\S\ref{sec:method-align}), slot-only masked diffusion loss (\S\ref{sec:method-loss}), and a lightweight abstention token (\S\ref{sec:method-repr}).

\subsection{Trailing-Padding Targets and Contiguous-Span Decoding}
\label{sec:method-align}

Consider a 4-token value slot ($N{=}4$) and our dedicated abstention token $\varnothing$ (\nulltok{}).
If \texttt{"Cause"} has the two-token span \texttt{"heavy rain"} while \texttt{"Time"} is absent, \method{} builds left-aligned targets:
\begin{align*}
  \texttt{"Cause"} &: [\texttt{heavy},\; \texttt{rain},\; \varnothing,\; \varnothing], \\
  \texttt{"Time"}  &: [\varnothing,\; \varnothing,\; \varnothing,\; \varnothing].
\end{align*}
We truncate training spans to the slot budget $N$. A present span shorter than $N$ starts at the first mask token in the slot, with all unused positions after its last token (\textbf{trailing padding}). An absent role has target $\varnothing$ at every position.

Why does padding placement matter?
In one pass, each position sees the sentence and the same masked template. Its prediction cannot condition on the tokens chosen at neighboring positions during that pass.
If training allows $\varnothing$ inside a span (for instance, $[\texttt{heavy}, \varnothing, \texttt{rain}, \varnothing]$ or $[\texttt{heavy}, \varnothing, \varnothing, \texttt{rain}]$), the same span has multiple valid placements and can be broken across positions, so independent per-position predictions easily mix tokens from incompatible alignments \citep{saharia2020imputer}.
We test this account against a \textbf{25\% interior-padding ablation} that sometimes inserts blanks between the tokens of an eligible training span (\S\ref{sec:exp-ablation}, Appendix~\ref{app:hyperparams}).
During inference, unconstrained decoding simply strips all $\varnothing$ tokens from each slot to recover each span.

\paragraph{Exact Contiguous-Span Decoding.}
For extractive tasks whose values are verbatim substrings of $x$ (FrameNet~1.7, SQuAD~2.0, WikiEvents, WDC-PAVE), we adapt autoregressive substring constraints to parallel MDLM infilling.
Because trailing padding assigns every span $s=(t_0,\ldots,t_{|s|-1})$ and the empty option $\varnothing$ a unique alignment over the $N$ slot positions, we can score all contiguous word substrings of $x$ fitting within $N$ ($\mathcal{C}(x,N)$) plus $\varnothing$ in a single pass from the per-position log probabilities $\log p_j(\cdot)$:
\begin{equation}
  \resizebox{0.86\linewidth}{!}{$\displaystyle \hat{s} = \operatorname*{argmax}_{s \in \mathcal{C}(x,N)\cup\{\varnothing\}} \Big(\sum_{j=0}^{|s|-1}\!\log p_j(t_j) + \sum_{j=|s|}^{N-1}\!\log p_j(\varnothing)\Big)$}
  \label{eq:span-map}
\end{equation}
This adds no extra forward pass: in one step, Eq.~\eqref{eq:span-map} directly returns the highest-scoring span or $\varnothing$; for multistep schedules, each step restricts candidates to spans matching already unmasked tokens.

\subsection{Slot-Only Training Objective}
\label{sec:method-loss}

Standard diffusion fine-tuning masks tokens across the entire JSON output, spending capacity on keys and punctuation that are always given as fixed context at test time.
Let $c$ denote the prompt and fixed JSON template, $y$ the target sequence, and $\mathcal{S}$ the token positions inside the value slots.
\method{} masks and computes loss strictly inside $\mathcal{S}$, leaving $c$ untouched.
For each training example, we sample a masking rate $t \sim \mathcal{U}(0,1)$, independently replace each position in $\mathcal{S}$ with \masktok{} with probability $t$ to form $\tilde{y}_t$, and minimize:
\begin{equation}
  \begin{aligned}
    \mathcal{L}(\theta) = \mathbb{E}_{t,\tilde{y}_t}\!\Big[
      &-\tfrac{1}{t}\sum_{i \in \mathcal{S}} \mathbf{1}\!\left[\tilde{y}_t^{(i)}{=}\text{\masktok{}}\right] \\[-3pt]
      &\qquad\quad \cdot \log p_\theta\!\left(y^{(i)} \mid c, \tilde{y}_t\right)
    \Big].
  \end{aligned}
  \label{eq:loss}
\end{equation}
Keeping the schema visible throughout training aligns the objective with template infilling while exposing the model to every masking level, from nearly complete slots to fully masked templates.

\subsection{Abstention Token and Parameterization}
\label{sec:method-repr}

We attach LoRA adapters ($r{=}16, \alpha{=}32$) to the attention layers and place a dedicated \textbf{\nulltok{} token} ($\varnothing$) in an unused embedding row (initialized from \padtok{} when available, else \eostok{}).
During training, we update only that embedding row alongside the LoRA parameters while freezing all other embeddings, then merge LoRA into the backbone at zero inference overhead (Appendix~\ref{app:hyperparams}).
Reusing \eostok{} directly matches \nulltok{} on FrameNet and out-of-domain frames (Appendix~\ref{app:ablation}), but overloads sequence termination with interior slot abstention and increases cross-task false abstention.

\section{Experiments}
\label{sec:experiments}

\subsection{Experimental Setup}
\label{sec:exp-setup}

\paragraph{Dataset and Buffer Size.}
We use the Open-SESAME~\citep{swayamdipta2017frame} FrameNet~1.7 splits \citep{baker1998berkeley}, retaining frames with at least one annotated role (18,865 train, 2,199 dev, and 6,223 test frames) and keeping the final annotated span when a role repeats.
On \texttt{os\_train}, 90.5\% of gold spans fit within 10 iLLaDA subwords and 97.1\% within 20 (Appendix~\ref{app:hyperparams}).
We train fixed-width models at $N{=}10$ to minimize training cost, then expand zero-shot to $N{=}20$ at inference to cover longer spans (\S\ref{sec:exp-gen}).
All runs use a single H100 GPU across LLaDA-8B-Instruct, iLLaDA-8B-Instruct, DreamOn-v0-7B, and Qwen2.5-7B-Instruct \citep{qwen2025qwen25}.

\paragraph{Supervised Baselines.}
We train five 3-seed baselines with matched LoRA adapters ($r{=}16, \alpha{=}32$):
(1)~\textbf{Non-Infilling MDLM SFT}, fine-tuning iLLaDA-8B directly on the \textsc{JSON-Complete} output without a fixed template (256-token masked canvas, EOS-padded);
(2)~\textbf{Full-Sequence SFT}, quoted \nulltok{} slots with loss over the full JSON output;
(3)~\textbf{Unquoted SFT}, slot-only trailing padding without fixed quotes (\texttt{"role":}~\maskshort{}$\times N$), emitting \texttt{"..."} or \texttt{null};
(4)~\textbf{Variable-Length SFT} (DreamOn-v0-7B), fine-tuning \deletetok{}/\expandtok{} per slot (Appendix~\ref{app:hyperparams}); and
(5)~\textbf{Matched AR SFT} (Qwen2.5-7B-Instruct) on the same \textsc{JSON-Complete} prompt and output, evaluated both unconstrained and with XGrammar schema-constrained decoding \citep{dong2025xgrammar}.

\paragraph{Schedules, Timing, and Significance Tests.}
Main comparisons average three seeds on the same 500 test frames (397 sentences, 882 scored present roles, 3,961 absent roles); we also evaluate \method{} on all 6,223 test frames.
We test four schedules (Figure~\ref{fig:schedules}): \textbf{1~tok/step} (avg.\ 194 steps), \textbf{4~toks/step} (48 steps), \textbf{8 steps}, and \textbf{1 step}.
Latency is H100 batch-8 wall-clock time per example (ms/ex), alongside analytical TFLOPs \citep{hoffmann2022chinchilla}; all 95\% CIs and paired bootstrap tests ($B{=}10{,}000$) resample at the sentence level (Table~\ref{tab:app-boot}).

\paragraph{Structural Adherence.}
Following \citet{xiong2026dllmctrlgen}, we evaluate structure validity (SV), field completeness (FC), and schema compliance (SC) using a strict unescaped JSON parser, so stray quotes, newlines, or fabricated keys count as errors. \textbf{SV} is the fraction of outputs parsing as valid JSON, \textbf{FC} is the fraction of required keys appearing once with a string value, and \textbf{SC} is the fraction of valid objects with the exact required key set and no missing, duplicate, or extra keys.

\subsection{Main Results}
\label{sec:exp-main}

\begin{table}[t]
  \centering
  \resizebox{\linewidth}{!}{%
  \begin{tabular}{llcc}
    \toprule
    \textbf{Model / Method} & \textbf{Schedule} & \textbf{Exact F1 $\uparrow$} & \textbf{Partial F1 $\uparrow$} \\
    \midrule
    Qwen2.5-7B-Instruct & Autoregressive & 0.772 \tiny{$\pm$0.005} & 0.806 \tiny{$\pm$0.006} \\
    DreamOn-v0-7B & 1 tok/step & 0.610 \tiny{$\pm$0.016} & 0.637 \tiny{$\pm$0.015} \\
    \midrule
    \multirow{3}{*}{iLLaDA-8B (No Infill)} & 1 step & 0.384 \tiny{$\pm$0.018} & 0.429 \tiny{$\pm$0.018} \\
     & 8 steps & 0.581 \tiny{$\pm$0.010} & 0.635 \tiny{$\pm$0.008} \\
     & 1 tok/step & 0.737 \tiny{$\pm$0.002} & 0.783 \tiny{$\pm$0.002} \\
    \midrule
    \multirow{4}{*}{iLLaDA-8B (Full-Seq)} & 1 step & 0.647 \tiny{$\pm$0.017} & 0.744 \tiny{$\pm$0.011} \\
     & 8 steps & 0.689 \tiny{$\pm$0.006} & 0.769 \tiny{$\pm$0.006} \\
     & 4 toks/step & 0.729 \tiny{$\pm$0.011} & 0.787 \tiny{$\pm$0.007} \\
     & 1 tok/step & 0.755 \tiny{$\pm$0.009} & 0.804 \tiny{$\pm$0.007} \\
    \midrule
    \rowcolor{rowtint} & 1 step & 0.756 \tiny{$\pm$0.002} & 0.814 \tiny{$\pm$0.002} \\
    \rowcolor{rowtint} & 8 steps & 0.768 \tiny{$\pm$0.002} & 0.820 \tiny{$\pm$0.001} \\
    \rowcolor{rowtint} & 4 toks/step & \second{0.778} \tiny{$\pm$0.004} & \second{0.821} \tiny{$\pm$0.005} \\
    \rowcolor{rowtint} \multirow{-4}{*}{\textbf{iLLaDA-8B + \method{}}} & 1 tok/step & \best{0.783} \tiny{$\pm$0.009} & \best{0.825} \tiny{$\pm$0.007} \\
    \bottomrule
  \end{tabular}%
  }
  \caption{\textbf{Fine-tuned results on FrameNet~1.7} (3-seed mean $\pm$ std; $N{=}20$; \method{} uses contiguous-span decoding). \best{Bold}/\second{underlined} mark best/second-best. Decoding steps and throughput for these models appear in Table~\ref{tab:app-speed}; full $N{=}10$, LLaDA-8B, and TFLOPs results appear in Tables~\ref{tab:app-int25} and~\ref{tab:app-boot}.}
  \label{tab:main-ft}
\end{table}

\paragraph{One-step MDLM vs.\ AR generation throughput.}
Table~\ref{tab:main-ft} compares our fine-tuned models on FrameNet~1.7 at buffer size $N{=}20$ (Figure~\ref{fig:speed}, Table~\ref{tab:app-speed}).
In a single unmasking pass, \method{} with contiguous-span decoding reaches 0.756 exact F1, approaching our fine-tuned Qwen2.5-7B autoregressive baseline at 0.772 exact F1 (Appendix~\ref{app:ablation}) while delivering 3.8$\times$ the throughput.
Under matched decoders, one-step \method{} beats Full-Sequence SFT with span decoding (0.756 vs.\ 0.699; Table~\ref{tab:app-boot}) and unconstrained (0.713 vs.\ 0.647) at higher or equal decoding throughput.

\paragraph{Multi-step scaling, non-infilling, and variable-length diffusion.}
Adding unmasking steps steadily improves \method{}, reaching 0.783 exact F1 at 1 token per step, while staying ahead of Full-Sequence SFT across every schedule (Table~\ref{tab:main-ft}).
Notably, one-step \method{} maintains 96.5\% of the 1 token per step exact F1, at 147$\times$ the throughput.
Without template infilling, fine-tuned iLLaDA-8B breaks JSON syntax under parallel decoding and still trails one-step \method{} even at 1 token per step (Table~\ref{tab:main-ft}).
By contrast, fine-tuned DreamOn-v0-7B reaches only 0.610 exact F1 at $10\times$ lower throughput than one-step \method{}, trailing in speed and accuracy.

\paragraph{Full test split, backbones, and oracle headroom.}
On all 6,223 eligible test frames, one-step \method{} achieves 0.748 exact F1, closely tracking the comparison subset and approaching published fine-tuned Qwen2.5-7B (0.762) and specialized parsers~\citep{devasier2025can}.
Across backbones, iLLaDA-8B and LLaDA-8B perform similarly at 1 token per step, while iLLaDA-8B pulls ahead in one step (Table~\ref{tab:app-boot}).
Restricting the template to present gold roles yields a 0.827 one-step upper bound (7 points above \method{}), whereas also supplying exact gold lengths raises 8-step F1 from 0.807 to 0.930 (Table~\ref{tab:app-oracle}), showing that most errors are span-boundary rather than absent-role errors.

\paragraph{Structural adherence.}
Both zero-shot iLLaDA and unconstrained zero-shot Qwen2.5-7B frequently break JSON or omit required keys, and S$^3$ still leaks extra keys despite high syntax validity (Table~\ref{tab:structural-adherence}).
Adding XGrammar enforces full schema compliance for Qwen2.5-7B with negligible overhead, matching unconstrained accuracy on the fine-tuned model while lowering zero-shot exact F1 from 0.265 to 0.167 by forcing absent keys into the output.
By contrast, fixed-template infilling with \method{} maintains 100\% schema compliance across our benchmarks without a grammar engine, requiring only standard JSON escaping for literal source quotes inside spans (Appendix~\ref{app:taxonomy}).

\begin{table}[t]
  \centering
  \resizebox{\linewidth}{!}{%
  \begin{tabular}{lccc}
    \toprule
    \textbf{Variant ($N{=}10$)} & \textbf{1-step F1} & \textbf{1 tok/step F1} & \textbf{Abs.\ FPR} \\
    \midrule
    \rowcolor{rowtint} \textbf{\method{} (Full)} & \best{0.696} & \best{0.747} & 3.1\% \\
    Full-Sequence SFT & 0.670 & 0.728 & 3.0\% \\
    25\% interior padding & 0.647 & 0.737 & 2.8\% \\
    \bottomrule
  \end{tabular}%
  }
  \caption{\textbf{\method{} training ablations on FrameNet~1.7} (iLLaDA-8B, unconstrained; 1-step Abs.\ FPR; full schedules and tests in Tables~\ref{tab:app-int25} and~\ref{tab:app-boot}).}
  \label{tab:ablations}
\end{table}

\subsection{Ablations: Objective and Padding}
\label{sec:exp-ablation}

Table~\ref{tab:ablations} compares training objectives and padding placement under unconstrained decoding at $N{=}10$.
All supervised variants reach one-step absent-role FPRs near 3\%, while slot-only training and trailing padding improve exact boundary accuracy on spans predicted for present roles.

\paragraph{Slot-only training and fixed quotes.}
Slot-only training keeps role names and JSON syntax visible during masking, matching template-infilling conditions at inference. Full-Sequence SFT also masks those tokens, forcing the model to predict values without always seeing their role names and to reconstruct syntax already supplied at test time, consistently underperforming \method{} across schedules (Table~\ref{tab:ablations}).
Keeping fixed quotes outside slots saves two mask tokens per slot; once slot capacity is matched, however, performance is not significantly different between quoted and unquoted templates across all schedules (Table~\ref{tab:app-boot}).

\paragraph{Abstention vs.\ one-step span accuracy.}
Replacing trailing padding with 25\% random interior padding tests the effect of padding placement on parallel decoding (Figure~\ref{fig:alignment}).
Under sequential decoding, interior padding costs at most 1.0 exact-F1 point on either backbone; in a single pass, however, exact F1 drops by 4.9 points on iLLaDA and 3.6 points on LLaDA (Table~\ref{tab:app-boot}).
Error analysis shows why: interior padding abstains reliably and detects present roles equally well, yet conditional exact match drops 5--6 points on both backbones under one-step decoding (Appendix~\ref{app:ablation}).

\paragraph{Token-level copy vs.\ contiguous-span decoding.}
Token-level copy constraints barely affect fine-tuned accuracy because \method{} already copies source words reliably, whereas contiguous-span decoding (Eq.~\eqref{eq:span-map}) boosts exact F1 by 3.5--4.2 points across parallel schedules and backbones with no extra forward pass (Table~\ref{tab:app-boot}).
Even unconstrained, one-step \method{} detects more present roles than Qwen2.5-7B (87.7\% vs.\ 84.6\%) but recovers exact boundaries less often; span decoding eliminates shifted and disjoint span errors, capturing most of the boundary gain of multistep decoding in a single pass (Table~\ref{tab:app-tax}).
Under the same span decoder, trailing padding still beats interior padding by 2.7 points in one pass, showing that decoding constraints complement rather than replace left-aligned training.

\subsection{Buffer Expansion and DreamOn}
\label{sec:exp-gen}

\paragraph{Zero-shot buffer expansion ($N{=}10 \to 20$).}
At $N{=}10$, long spans frequently saturate the buffer and get truncated.
Doubling the buffer zero-shot to $N{=}20$ adds 11\% compute (Table~\ref{tab:app-int25}), cuts truncation, and lifts exact F1 by 1.6--1.7 points at 8 steps (Table~\ref{tab:app-boot}) and 2.5 points in one-step span decoding.
Across span lengths at $N{=}20$ (Figure~\ref{fig:ablation}), \method{} matches or exceeds Qwen2.5-7B on short and medium spans, leaving the gap concentrated in 11+ word spans: a third of those exceed 20 subwords, and among those that fit, one-step \method{} closes most of the gap while Full-Sequence SFT recovers none.
Crucially, only slot-only trailing-padding training generalizes to $N{=}20$, since left-aligned spans stay anchored at position~0 regardless of how many \nulltok{} slots follow; interior padding and Full-Sequence SFT fail to benefit (Table~\ref{tab:app-int25}).

\paragraph{DreamOn's mask trade-off.}
Development trajectories explain DreamOn's low accuracy (Appendix~\ref{app:taxonomy}): 2 masks empty 99\% of absent slots but delete 80\% of 4+ word spans, while 4 masks cut deletions to 26\% yet drop absent-slot abstention to 60\%, halving exact F1 at over $4\times$ runtime.

\subsection{Out-of-Domain Fact-Checking Frames}
\label{sec:exp-ood}

We evaluate FrameNet-trained models zero-shot on 2,774 factual-claim annotations from \mbox{\citet{arslan2020modeling}} across eight seen and nine unseen frames, including the \texttt{Vote} and \texttt{OECD} subsets \citep{devasier2024claimlens,devasier2025task} (Appendix~\ref{app:ood}).

\begin{table}[t]
  \centering
  \resizebox{\linewidth}{!}{%
  \begin{tabular}{lccccc}
    \toprule
    \textbf{Model} & \textbf{All} & \textbf{Seen} & \textbf{Unseen} & \textbf{Vote/OECD} & \textbf{ms $\downarrow$} \\
    \midrule
    iLLaDA-8B (zero-shot) & 0.001 & 0.000 & 0.005 & 0.000/0.003 & 74 \\
    Qwen2.5-7B (zero-shot) & 0.338 & 0.332 & 0.349 & 0.587/0.260 & 220 \\
    \midrule
    Qwen2.5-7B SFT & \best{0.616} & \best{0.707} & \second{0.465} & 0.612/0.335 & 390 \\
    iLLaDA-8B (Full-Seq) & 0.494 & 0.554 & 0.396 & 0.524/0.288 & \best{93} \\
    \midrule
    \rowcolor{rowtint} LLaDA-8B + \method{} & 0.574 & 0.652 & 0.446 & \best{0.637}/0.310 & \second{234} \\
    \rowcolor{rowtint} \textbf{iLLaDA-8B + \method{}} (1 step) & 0.594 & 0.670 & \best{0.470} & 0.616/\best{0.347} & \best{93} \\
    \rowcolor{rowtint} \textbf{iLLaDA-8B + \method{}} (8 steps) & \second{0.602} & \second{0.686} & 0.463 & \second{0.620}/\second{0.341} & 684 \\
    \bottomrule
  \end{tabular}%
  }
  \caption{\textbf{Zero-shot out-of-domain exact F1 ($\uparrow$) on factual-claim frames} (\citealp{arslan2020modeling}). Results report 3-seed mean. Full controls in Table~\ref{tab:app-ood-full}.}
  \label{tab:ood}
\end{table}

On unseen frames, one-step \method{} maintains 100\% structural adherence, cuts absent-role false fills from 100\% to 4.7\% (Table~\ref{tab:app-ood-full}), and matches fine-tuned Qwen2.5-7B in exact F1 at 4.2$\times$ the throughput (Table~\ref{tab:ood}); on \texttt{Vote}, it also matches ClaimLens's in-domain RoBERTa models \citep{devasier2024claimlens}.
Our FrameNet ablations hold out of domain as well: trailing padding remains critical in one pass, slot-only training outperforms Full-Sequence SFT by 10 points, and span decoding adds 3.9 points (Table~\ref{tab:app-ood-full}). Remaining errors stem mainly from convention shifts shared by diffusion and AR models (Appendix~\ref{app:ood}).

\subsection{Cross-Task Abstention Transfer}
\label{sec:exp-transfer}

We evaluate frozen FrameNet-trained iLLaDA-8B checkpoints alongside base iLLaDA-8B and S$^3$ across three transfer benchmarks spanning increasing distance from FrameNet:
WikiEvents \citep{li2021document} for document-level event roles,
WDC-PAVE \citep{baumann2024wdcpave} for e-commerce product-attribute extraction, and
SQuAD~2.0 \citep{rajpurkar2018squad} for single-slot extractive QA.
Single-pass models decode with $N{=}20$ contiguous-span constraints, while S$^3$ uses its 16-step $N{=}16$ setup. We report empty-slot false-fill rate (\textbf{FPR}) and task \textbf{F1} (details in Appendix~\ref{app:transfer}).

\begin{table}[t]
  \centering
  \resizebox{\linewidth}{!}{%
  \begin{tabular}{lrrrrrr}
    \toprule
    \multicolumn{7}{l}{\textit{Forward transfer (trained on FrameNet~1.7; 3-seed mean)}} \\
    & \multicolumn{2}{c}{\textbf{SQuAD~2.0}} & \multicolumn{2}{c}{\textbf{WikiEvents}} & \multicolumn{2}{c}{\textbf{WDC-PAVE}} \\
    \cmidrule(lr){2-3}\cmidrule(lr){4-5}\cmidrule(lr){6-7}
    \textbf{Model} & FPR$\downarrow$ & F1$\uparrow$ & FPR$\downarrow$ & F1$\uparrow$ & FPR$\downarrow$ & F1$\uparrow$ \\
    \midrule
    Qwen2.5-7B SFT & \best{8.1} & \best{74.2} & 8.4 & 15.4 & \best{1.1} & 50.8 \\
    iLLaDA-8B (zero-shot) & 100.0 & 15.8 & 100.0 & 0.0 & 100.0 & 0.0 \\
    iLLaDA-8B + S$^3$\textsuperscript{*} & 99.6\textsuperscript{$\dagger$} & 20.3\textsuperscript{$\dagger$} & 88.5 & 0.5 & 43.4 & 1.9 \\
    iLLaDA-8B (Full-Seq) & 60.6 & 49.7 & \best{5.9} & 13.5 & 1.8 & 48.7 \\
    \rowcolor{rowtint} \textbf{iLLaDA-8B + \method{}} & 52.3 & 58.6 & 6.5 & \best{16.6} & 4.2 & \best{57.4} \\
    \midrule
    \multicolumn{7}{l}{\textit{Reverse transfer (trained on SQuAD~2.0 + WDC-PAVE; seed~42)}} \\
    & \multicolumn{2}{c}{\textbf{FrameNet}} & \multicolumn{2}{c}{\textbf{WikiEvents}} & & \\
    \cmidrule(lr){2-3}\cmidrule(lr){4-5}
    \textbf{Model} & FPR$\downarrow$ & F1$\uparrow$ & FPR$\downarrow$ & F1$\uparrow$ & & \\
    \midrule
    iLLaDA-8B (zero-shot)\textsuperscript{*} & 97.3 & 0.5 & 100.0 & 0.0 & & \\
    Qwen2.5-7B (zero-shot) & 13.2 & 26.5 & 59.8 & 7.5 & & \\
    \rowcolor{rowtint} \textbf{iLLaDA-8B + \method{}} & \best{11.4} & \best{28.4} & \best{52.2} & \best{11.1} & & \\
    \bottomrule
  \end{tabular}%
  }
  \caption{\textbf{Cross-task abstention transfer} (\%). SQuAD~2.0 rows use the full dev set except \textsuperscript{$\dagger$}~500 examples, and \textsuperscript{*}~denotes best-effort cleanup. Full controls appear in Appendix~\ref{app:transfer}.}
  \label{tab:transfer}
\end{table}

\paragraph{Forward transfer.}
Zero-shot iLLaDA fills every empty slot and S$^3$ fails to abstain across all three benchmarks (Table~\ref{tab:app-transfer-s3}).
Without target-task training, FrameNet-trained \method{} sharply reduces false fills and outperforms Full-Sequence SFT (Table~\ref{tab:transfer}).
Zero-shot Qwen2.5-7B stays stronger on SQuAD~2.0 and WDC-PAVE (Table~\ref{tab:app-transfer-s3}), while \method{} matches Qwen2.5-7B SFT on WikiEvents and outperforms it on WDC-PAVE.

\paragraph{Reverse transfer.}
To avoid leaking event-argument structure into FrameNet, we exclude WikiEvents and train iLLaDA-8B with \method{} solely on SQuAD~2.0 and WDC-PAVE.
Without role or event supervision, \method{} transfers abstention to unseen FrameNet~1.7 schemas, matching zero-shot Qwen2.5-7B in one pass (Table~\ref{tab:transfer}), and also transfers zero-shot to WikiEvents.

\section{Conclusion}
\label{sec:discussion}
\label{sec:conclusion}

Off-the-shelf MDLMs fail at fixed-template infilling whenever fields can be absent or have unknown length across every training-free mechanism we tested.
Token Abstention Training (\method{}) resolves both failure modes without architecture changes or extra passes by combining left-aligned spans, trailing \nulltok{} padding, and a slot-only masked diffusion loss.
This alignment enables zero-shot buffer expansion and single-pass contiguous-span decoding, so one-step iLLaDA-8B at $N{=}20$ approaches KV-cached Qwen2.5-7B at $3.8\times$ the throughput with 100\% schema compliance, with buffer overflow as its main bottleneck.

More broadly, explicit abstention turns bidirectional diffusion from a throughput liability into a parallel-decoding advantage on sparse schemas, outperforming both non-infilling and variable-length diffusion while preserving schema structure without an external grammar engine.
Because parameter count cancels to first order in single-pass roofline scaling (Appendix~\ref{app:hyperparams}), these throughput gains should carry over to larger bidirectional MDLMs on compute-rich accelerators.
Moreover, since learned \nulltok{} abstention transfers zero-shot to unseen schemas and across distinct extraction tasks, incorporating an explicit abstention token during MDLM pretraining or mid-training could make structured template infilling a native zero-shot capability.
Extending abstention to adaptive per-slot budgets, multi-span records, and generative schemas remains promising future work.

\section*{Limitations}

We highlight three main limitations of this study:
\begin{itemize}[nosep,leftmargin=*,topsep=2pt]
  \item \textbf{Schema and alignment.} Both fine-tuned diffusion backbones belong to the LLaDA family, and our cross-task evaluation uses iLLaDA while supplying gold event triggers and types on WikiEvents. Each template slot holds a single contiguous text span. In addition, our interior-padding ablation varies both positional alignment and contiguity; testing deterministic interior placements would separate those factors.
  \item \textbf{Throughput.} Our reported speedup compares standard HuggingFace inference against \textsc{JSON-Complete} AR generation; optimized AR serving engines or a shorter format listing only present roles could narrow the gap. Section~\ref{sec:exp-main} also cites a specialized span parser whose inference throughput we did not directly benchmark.
  \item \textbf{Evaluation scope.} All five benchmarks are in English, and FrameNet evaluation provides gold predicates and frames while filtering out instances with no annotated frame elements. We compare all models and schedules on a shared 500-example FrameNet test subset because running all 6,223 test frames across every seed and 1-token-per-step schedule is prohibitively slow; our full-split check on one \method{} seed confirms close agreement, though it includes that subset.
\end{itemize}

\section*{Ethics Statement}
This work uses publicly available FrameNet~1.7, factual-claim \citep{arslan2020modeling}, SQuAD~2.0 \citep{rajpurkar2018squad}, WikiEvents \citep{li2021document}, and WDC-PAVE \citep{baumann2024wdcpave} annotations together with open-weight language models for span extraction research. We foresee no direct societal or ethical risks beyond standard compute considerations for single-GPU LoRA fine-tuning of 7B--8B models.

\bibliography{custom}

\appendix
\renewcommand{\dbltopfraction}{0.85}
\renewcommand{\topfraction}{0.85}
\renewcommand{\textfraction}{0.10}
\renewcommand{\floatpagefraction}{0.65}

\section{Decoding Schedules and Design Trade-offs}
\label{app:schedules}

\begin{figure*}[t]
  \centering
  \includegraphics[width=0.92\textwidth]{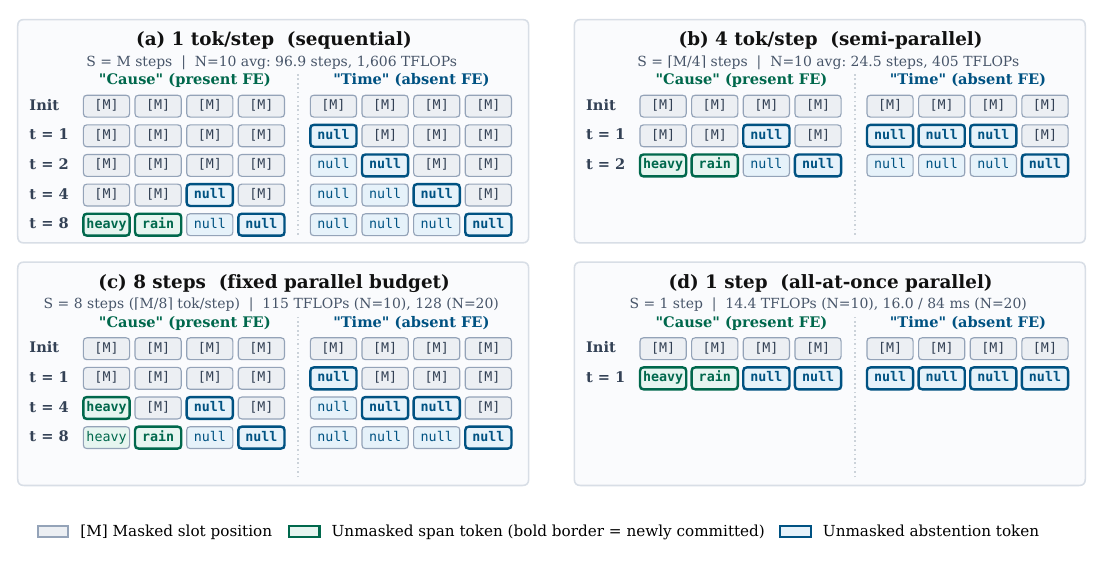}
  \vspace{-3pt}
  \caption{\textbf{The four \method{} fixed-width decoding schedules evaluated in Table~\ref{tab:main-ft}} on a two-slot template ($M{=}8$ masks: present \texttt{Cause} and absent \texttt{Time}). Panel headers report FrameNet~1.7 average step counts and analytical TFLOPs/example on iLLaDA-8B.}
  \label{fig:schedules}
  \vspace{-4pt}
\end{figure*}

Figure~\ref{fig:schedules} illustrates the four fixed-width decoding schedules evaluated in Section~\ref{sec:experiments}, and Table~\ref{tab:app-speed} reports the corresponding step counts, latency, and throughput for every model in Table~\ref{tab:main-ft}, including decoder-matched one-step unconstrained and span-decoded rows.
In Figure~\ref{fig:speed}, our \method{}, Full-Sequence SFT, DreamOn, and matched Qwen2.5-7B (0.772 F1, 322\,ms/ex) evaluations use the shared 500-example test subset, whereas the gray Qwen2.5 0.5B--32B reference curve pairs published full-test FrameNet~1.7 F1 from \citet{devasier2025can} (0.762 at 7B) with matched \textsc{JSON-Complete} H100 latency.

At each step, the model runs one forward pass over the full sequence and unmasks the highest-confidence remaining positions: \textbf{(a)}~1 token per step ($S{=}M$), \textbf{(b)}~4 tokens per step ($S{=}\lceil M/4\rceil$), \textbf{(c)}~a fixed budget of 8 parallel steps, and \textbf{(d)}~1-step parallel decoding unmasking all $M$ positions at once.

\method{} differs from variable-length editing with \deletetok{}/\expandtok{}: it keeps all slot positions and rotary position embeddings static during decoding, runs in a constant number of parallel steps rather than sequential expansions, and applies to any standard MDLM backbone without edit pretraining. In exchange, \method{} allocates $N$ masks per absent slot and clips spans exceeding $N$, whereas variable-length methods can in principle shrink empty slots toward zero and expand beyond $N$.

\begin{table}[t]
  \centering
  \resizebox{\linewidth}{!}{%
  \begin{tabular}{llccc}
    \toprule
    \textbf{Model / Method} & \textbf{Schedule} & \textbf{Steps $\downarrow$} & \textbf{ms/ex $\downarrow$} & \textbf{ex/s $\uparrow$} \\
    \midrule
    Qwen2.5-7B-Instruct & Autoregressive & 58.7 & 322 & 3.11 \\
    DreamOn-v0-7B & 1 tok/step (var.\ len.) & $\ge$19.7 & 857 & 1.17 \\
    \midrule
    \multirow{3}{*}{iLLaDA-8B (No Infill)} & 1 step & 1 & \best{70} & \best{14.29} \\
     & 8 steps & 8 & 552 & 1.81 \\
     & 1 tok/step & 256 & 17,611 & 0.06 \\
    \midrule
    \multirow{5}{*}{iLLaDA-8B (Full-Seq)} & 1 step (unconst.) & 1 & 75 & 13.33 \\
     & 1 step (+ span) & 1 & 114 & 8.77 \\
     & 8 steps & 8 & 774 & 1.29 \\
     & 4 toks/step & 48.4 & 2,986 & 0.33 \\
     & 1 tok/step & 193.7 & 11,895 & 0.08 \\
    \midrule
    \rowcolor{rowtint} & 1 step (unconst.) & 1 & \second{74} & \second{13.57} \\
    \rowcolor{rowtint} & 1 step (+ span) & 1 & 84 & 11.90 \\
    \rowcolor{rowtint} & 8 steps (+ span) & 8 & 617 & 1.62 \\
    \rowcolor{rowtint} & 4 toks/step (+ span) & 48.4 & 3,106 & 0.32 \\
    \rowcolor{rowtint} \multirow{-5}{*}{\textbf{iLLaDA-8B + \method{}}} & 1 tok/step (+ span) & 193.7 & 12,351 & 0.08 \\
    \bottomrule
  \end{tabular}%
  }
  \caption{\textbf{Decoding steps, latency, and throughput for Table~\ref{tab:main-ft} models on FrameNet~1.7} ($n{=}500$, $N{=}20$, single H100, batch size~8). \best{Bold}/\second{underlined} mark fastest/second-fastest. Full-Seq + span shares the same architecture and forward-pass cost as \method{} + span, with the higher latency reflecting host variance during CPU candidate scoring.}
  \label{tab:app-speed}
\end{table}

\section{Complete Ablations and Sentence-Clustered Bootstrap Tests}
\label{app:bootstrap}
\label{app:ablation}

\begin{figure}[t]
  \centering
  \includegraphics[width=\columnwidth]{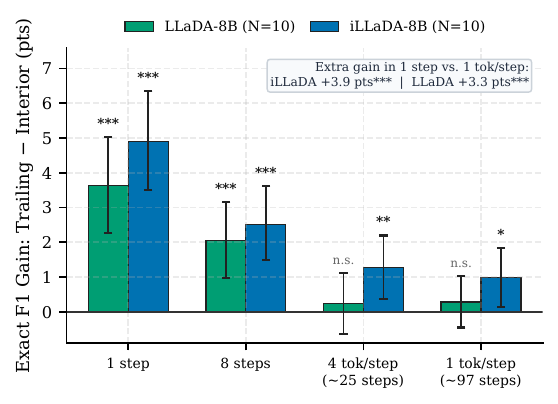}
  \vspace{-12pt}
  \caption{\textbf{Exact F1 gain of trailing over 25\% interior padding} ($n{=}500$, 3 seeds, $N{=}10$). Error bars show 95\% CIs (*, **, ***: $p{<}0.05, 0.01, 0.001$; \texttt{n.s.}: not significant).}
  \label{fig:alignment}
  \vspace{-4pt}
\end{figure}

Figure~\ref{fig:alignment} and Table~\ref{tab:app-int25} report complete 3-seed metrics across all decoding schedules for our supervised ablations and controls, including absent-role false positive rate (\textbf{Abs.\ FPR}), present-role recall (\textbf{Pres.\ R}), and conditional exact match (\textbf{Cond.\ Ex}). For comparison, unconstrained one-step \method{} averages 3.1\% absent-role FPR, 87.7\% present-role recall, and 80.0\% conditional exact match on iLLaDA-8B, with similar rates on LLaDA-8B.

Table~\ref{tab:app-oracle} reports oracle gold-role and exact-length upper bounds, and Table~\ref{tab:app-zs-ci} gives zero-shot F1 scores with 95\% confidence intervals. Table~\ref{tab:app-boot} lists our two-sided sentence-clustered paired bootstrap tests over 10,000 resamples of the 397 unique test sentences. Every core headline comparison with $p \le 0.001$ survives Bonferroni correction across all 28 tests, whereas marginal secondary tests with $p \in [0.007, 0.047]$, such as 8-step buffer expansion and 1-tok/step interior padding, do not.

Output verbatim rates explain why Eq.~\eqref{eq:span-map} matters only for parallel MDLM decoding: across all three seeds, 100.0\% of fine-tuned Qwen2.5-7B's non-empty predictions (2,536/2,536) are already exact contiguous word spans of the input sentence, whereas unconstrained one-step \method{} produces valid contiguous word spans on 88.3\% of predictions before Eq.~\eqref{eq:span-map} restores exact contiguity.

\paragraph{Why Dedicated \nulltok{} Instead of Reusing \eostok{}.}
As an alternative to adding \nulltok{}, we evaluated \textbf{EOS SFT}, which trains iLLaDA-8B under the same slot-only trailing-padding objective using the model's existing \eostok{} token as the blank target.
Across FrameNet~1.7 schedules (Tables~\ref{tab:app-int25} and~\ref{tab:app-boot}) and out-of-domain factual claims (Table~\ref{tab:app-ood-full}), EOS SFT matches \method{} closely with no statistically significant difference in F1.

Despite this parity on fixed-template benchmarks, we prefer a dedicated \nulltok{} token over \eostok{} reuse for architectural reasons: overloading a special control token forces \eostok{} to serve double duty as both the global sequence terminator and a within-slot blank marker, complicating decoder parsing and risking instability outside template infilling.
Empirically, reusing \eostok{} also leads to higher cross-seed variance in parallel decoding (Table~\ref{tab:app-int25}) and shifts cross-task transfer toward more aggressive abstention, yielding higher SQuAD~2.0 F1 but substantially higher false abstention across all three tasks (Table~\ref{tab:app-transfer-s3}).
Allocating an unused embedding row to \nulltok{} keeps sequence termination and slot abstention cleanly decoupled at zero inference cost.

\begin{table*}[t]
  \centering
  \resizebox{\linewidth}{!}{%
  \begin{tabular}{@{}llccccccc@{}}
    \toprule
    \textbf{Ablation / Control Variant} & \textbf{Decoding / Setting} & \textbf{Exact F1 $\uparrow$} & \textbf{Partial F1 $\uparrow$} & \textbf{Abs.\ FPR $\downarrow$} & \textbf{Pres.\ R $\uparrow$} & \textbf{Cond.\ Ex $\uparrow$} & \textbf{Steps $\downarrow$} & \textbf{TFLOPs $\downarrow$} \\
    \midrule
    \multirow{5}{*}{iLLaDA (EOS SFT)} & 1 tok/step & 0.746 \tiny{$\pm$0.001} & 0.815 \tiny{$\pm$0.003} & 2.6\% & 86.6\% & 85.3\% & 96.9 & 1,605.8 \\
     & 4 toks/step & 0.728 \tiny{$\pm$0.004} & 0.801 \tiny{$\pm$0.002} & 2.7\% & 86.7\% & 83.6\% & 24.5 & 404.9 \\
     & 8 steps & 0.709 \tiny{$\pm$0.013} & 0.790 \tiny{$\pm$0.008} & 2.8\% & 87.1\% & 81.3\% & 8.0 & 115.2 \\
     & 8 steps ($N{=}20$, zero-shot) & 0.734 \tiny{$\pm$0.009} & 0.796 \tiny{$\pm$0.005} & 2.9\% & 87.2\% & 84.2\% & 8.0 & 127.9 \\
     & 1 step (all at once) & 0.695 \tiny{$\pm$0.012} & 0.780 \tiny{$\pm$0.007} & 2.8\% & 86.7\% & 79.7\% & 1.0 & 14.4 \\
    \midrule
    \multirow{5}{*}{iLLaDA (25\% interior)} & 1 tok/step & 0.737 \tiny{$\pm$0.001} & 0.809 \tiny{$\pm$0.002} & 2.4\% & 85.6\% & 84.6\% & 96.9 & 1,605.8 \\
     & 4 toks/step & 0.722 \tiny{$\pm$0.001} & 0.798 \tiny{$\pm$0.001} & 2.6\% & 86.8\% & 82.6\% & 24.5 & 404.9 \\
     & 8 steps & 0.692 \tiny{$\pm$0.008} & 0.780 \tiny{$\pm$0.007} & 2.7\% & 87.5\% & 78.9\% & 8.0 & 115.2 \\
     & 8 steps ($N{=}20$, zero-shot) & 0.688 \tiny{$\pm$0.028} & 0.769 \tiny{$\pm$0.019} & 2.7\% & 87.0\% & 78.8\% & 8.0 & 127.9 \\
     & 1 step (all at once) & 0.647 \tiny{$\pm$0.014} & 0.748 \tiny{$\pm$0.007} & 2.8\% & 87.3\% & 74.0\% & 1.0 & 14.4 \\
    \midrule
    \multirow{5}{*}{LLaDA (25\% interior)} & 1 tok/step & 0.739 \tiny{$\pm$0.001} & 0.807 \tiny{$\pm$0.003} & 2.6\% & 85.3\% & 85.4\% & 96.9 & 1,582.1 \\
     & 4 toks/step & 0.721 \tiny{$\pm$0.002} & 0.796 \tiny{$\pm$0.004} & 2.8\% & 85.7\% & 83.4\% & 24.5 & 398.9 \\
     & 8 steps & 0.677 \tiny{$\pm$0.006} & 0.769 \tiny{$\pm$0.007} & 3.1\% & 86.7\% & 78.3\% & 8.0 & 113.6 \\
     & 8 steps ($N{=}20$, zero-shot) & 0.677 \tiny{$\pm$0.006} & 0.763 \tiny{$\pm$0.004} & 3.0\% & 86.5\% & 78.2\% & 8.0 & 126.1 \\
     & 1 step (all at once) & 0.635 \tiny{$\pm$0.004} & 0.741 \tiny{$\pm$0.005} & 3.2\% & 86.6\% & 73.7\% & 1.0 & 14.2 \\
    \midrule
    \multirow{5}{*}{iLLaDA (Unquoted SFT)} & 1 tok/step & 0.724 \tiny{$\pm$0.006} & 0.805 \tiny{$\pm$0.005} & 2.5\% & 85.8\% & 83.1\% & 96.9 & 1,605.8 \\
     & 4 toks/step & 0.716 \tiny{$\pm$0.005} & 0.799 \tiny{$\pm$0.006} & 2.5\% & 85.8\% & 82.2\% & 24.5 & 404.9 \\
     & 8 steps & 0.699 \tiny{$\pm$0.004} & 0.785 \tiny{$\pm$0.005} & 2.6\% & 86.4\% & 80.2\% & 8.0 & 115.2 \\
     & 8 steps ($N{=}20$, zero-shot) & 0.733 \tiny{$\pm$0.003} & 0.792 \tiny{$\pm$0.006} & 2.7\% & 86.7\% & 84.1\% & 8.0 & 127.9 \\
     & 1 step (all at once) & 0.685 \tiny{$\pm$0.006} & 0.773 \tiny{$\pm$0.003} & 3.0\% & 86.4\% & 79.2\% & 1.0 & 14.4 \\
    \midrule
    \multirow{6}{*}{iLLaDA (Unquoted, cap.-matched)} & 1 tok/step ($N{=}12$) & 0.741 \tiny{$\pm$0.002} & 0.811 \tiny{$\pm$0.003} & 2.4\% & 85.4\% & 85.0\% & 116.2 & --- \\
     & 8 steps ($N{=}12$) & 0.711 \tiny{$\pm$0.010} & 0.791 \tiny{$\pm$0.009} & 2.5\% & 86.4\% & 81.2\% & 8.0 & --- \\
     & 1 step ($N{=}12$) & 0.692 \tiny{$\pm$0.008} & 0.776 \tiny{$\pm$0.006} & 2.9\% & 86.9\% & 79.5\% & 1.0 & --- \\
     & 1 tok/step ($N{=}22$, zero-shot) & 0.780 \tiny{$\pm$0.003} & 0.825 \tiny{$\pm$0.003} & 2.3\% & 85.7\% & 89.2\% & 213.1 & --- \\
     & 8 steps ($N{=}22$, zero-shot) & 0.731 \tiny{$\pm$0.008} & 0.794 \tiny{$\pm$0.008} & 2.6\% & 86.2\% & 83.9\% & 8.0 & --- \\
     & 1 step ($N{=}22$, zero-shot) & 0.710 \tiny{$\pm$0.004} & 0.778 \tiny{$\pm$0.005} & 2.9\% & 87.2\% & 81.5\% & 1.0 & --- \\
    \midrule
    \multirow{5}{*}{iLLaDA (Full-Sequence SFT)} & 1 tok/step & 0.728 \tiny{$\pm$0.005} & 0.801 \tiny{$\pm$0.004} & 2.5\% & 84.8\% & 84.2\% & 96.9 & 1,605.8 \\
     & 4 toks/step & 0.712 \tiny{$\pm$0.007} & 0.786 \tiny{$\pm$0.007} & 2.7\% & 85.5\% & 82.3\% & 24.5 & 404.9 \\
     & 8 steps & 0.698 \tiny{$\pm$0.004} & 0.779 \tiny{$\pm$0.006} & 2.8\% & 86.3\% & 80.5\% & 8.0 & 115.2 \\
     & 8 steps ($N{=}20$, zero-shot) & 0.689 \tiny{$\pm$0.006} & 0.769 \tiny{$\pm$0.006} & 2.9\% & 86.6\% & 79.5\% & 8.0 & 127.9 \\
     & 1 step (all at once) & 0.670 \tiny{$\pm$0.009} & 0.761 \tiny{$\pm$0.011} & 3.0\% & 86.5\% & 77.4\% & 1.0 & 14.4 \\
    \midrule
    DreamOn SFT (baseline) & Gold roles (variable-length) & 0.645 \tiny{$\pm$0.011} & 0.673 \tiny{$\pm$0.010} & --- & 59.6\% & 86.4\% & $\ge$3.9 & $\ge$45.7 \\
    \bottomrule
  \end{tabular}%
  }
  \caption{\textbf{Complete 5-schedule, 3-seed metrics for supervised ablations and controls} ($n{=}500$, seeds $\{42,43,44\}$). Metric abbreviations are defined in Appendix~\ref{app:ablation}.}
  \label{tab:app-int25}
\end{table*}

\begin{table*}[t]
  \centering
  \resizebox{\ifdim\width>\linewidth\linewidth\else\width\fi}{!}{%
  \begin{tabular}{@{}llcccc@{}}
    \toprule
    \textbf{Model / Training Variant} & \textbf{Gold-Role Setting (8 steps unless noted)} & \textbf{Exact F1 $\uparrow$} & \textbf{Partial F1 $\uparrow$} & \textbf{Abstained} & \textbf{Cond.\ Ex $\uparrow$} \\
    \midrule
    \multirow{4}{*}{Zero-Shot iLLaDA-8B} & Oracle length, unconstrained & 0.804 & 0.857 & 0.0\% & 80.4\% \\
     & Oracle length, + token copy & 0.817 & 0.874 & 0.0\% & 81.7\% \\
     & Oracle length, + contiguous span (joint) & 0.844 & 0.886 & 0.0\% & 84.4\% \\
     & Oracle length, + contiguous span (mean-tok) & 0.772 & 0.835 & 0.0\% & 77.2\% \\
    \midrule
    \multirow{4}{*}{Zero-Shot LLaDA-8B} & Oracle length, unconstrained & 0.763 & 0.814 & 0.0\% & 76.3\% \\
     & Oracle length, + token copy & 0.777 & 0.839 & 0.0\% & 77.7\% \\
     & Oracle length, + contiguous span (joint) & 0.822 & 0.861 & 0.0\% & 82.2\% \\
     & Oracle length, + contiguous span (mean-tok) & 0.721 & 0.780 & 0.0\% & 72.1\% \\
    \midrule
    \multirow{3}{*}{Full-Sequence SFT (iLLaDA, s42)} & Oracle length, unconstrained & 0.907 & 0.935 & 3.5\% & 92.4\% \\
     & Oracle length, + contiguous span (joint) & 0.912 & 0.942 & 4.3\% & 93.2\% \\
     & Oracle length, \nulltok{} suppressed & 0.940 & 0.961 & 0.0\% & 94.0\% \\
    \midrule
    EOS SFT (iLLaDA, s42) & Oracle length, unconstrained & 0.922 & 0.941 & 4.1\% & 94.2\% \\
    \midrule
    \multirow{7}{*}{\method{} (iLLaDA-8B)} & Oracle length, unconstrained (3 seeds) & 0.930 \tiny{$\pm$0.005} & 0.949 \tiny{$\pm$0.006} & 4.2\% & 95.1\% \\
     & Oracle length, unconstrained (s42) & 0.935 & 0.955 & 3.7\% & 95.3\% \\
     & Oracle length, + token copy (s42) & 0.934 & 0.954 & 3.9\% & 95.3\% \\
     & Oracle length, + contiguous span (s42) & 0.938 & 0.957 & 4.0\% & 95.7\% \\
     & \textbf{Oracle length, \nulltok{} suppressed (s42)} & \best{0.963} & \best{0.974} & 0.0\% & \best{96.3\%} \\
     & Fixed $N{=}10$, 8 steps (3 seeds) & 0.807 \tiny{$\pm$0.003} & 0.883 \tiny{$\pm$0.002} & 7.8\% & 84.1\% \\
     & Fixed $N{=}20$, 1 step + span (3 seeds) & 0.827 \tiny{$\pm$0.008} & 0.890 \tiny{$\pm$0.004} & 8.4\% & 86.5\% \\
    \midrule
    \method{} (LLaDA-8B, s42) & Oracle length, unconstrained & 0.934 & 0.952 & 3.9\% & 95.3\% \\
    \bottomrule
  \end{tabular}%
  }
  \caption{\textbf{Localization with gold role information} ($n{=}500$, 8 steps unless noted). Oracle-length rows supply both role presence and exact gold lengths; fixed-width rows supply role presence only.}
  \label{tab:app-oracle}
\end{table*}

\begin{table*}[t]
  \centering
  \scriptsize
  \begin{tabular*}{\linewidth}{@{\extracolsep{\fill}}lrrrr@{}}
    \toprule
    \textbf{Comparison ($B - A$; 3-seed mean unless noted)} & \textbf{$\Delta$ Exact F1 (95\% CI)} & \textbf{$p_{\text{exact}}$} & \textbf{$\Delta$ Partial F1 (95\% CI)} & \textbf{$p_{\text{partial}}$} \\
    \midrule
    \multicolumn{5}{@{}l}{\textit{Trailing vs.\ Interior Padding Interaction (Paired Difference-in-Differences: $\Delta_{\text{parallel}} - \Delta_{\text{1-tok/step}}$)}} \\
    iLLaDA: 1 step vs.\ 1 tok/step DiD & $+0.039$ [+0.025, +0.054] & \textbf{$<$0.0001} & $+0.025$ [+0.014, +0.036] & \textbf{$<$0.0001} \\
    iLLaDA: 8 steps ($N{=}20$) vs.\ 1 tok/step DiD & $+0.035$ [+0.021, +0.049] & \textbf{$<$0.0001} & $+0.020$ [+0.009, +0.031] & \textbf{0.0002} \\
    LLaDA: 1 step vs.\ 1 tok/step DiD & $+0.033$ [+0.019, +0.049] & \textbf{$<$0.0001} & $+0.020$ [+0.009, +0.031] & \textbf{$<$0.0001} \\
    LLaDA: 8 steps ($N{=}20$) vs.\ 1 tok/step DiD & $+0.035$ [+0.021, +0.049] & \textbf{$<$0.0001} & $+0.020$ [+0.009, +0.030] & \textbf{$<$0.0001} \\
    \midrule
    \multicolumn{5}{@{}l}{\textit{3-Seed Component and Padding Ablations ($N{=}10$ unconstrained unless noted)}} \\
    iLLaDA: \method{} vs.\ 25\% Interior (1 tok/step) & $+0.010$ [+0.001, +0.018] & \textbf{0.0196} & $+0.005$ [$-$0.002, +0.013] & 0.1764 \\
    iLLaDA: \method{} vs.\ 25\% Interior (1 step) & $+0.049$ [+0.035, +0.063] & \textbf{$<$0.0001} & $+0.030$ [+0.020, +0.041] & \textbf{$<$0.0001} \\
    LLaDA: \method{} vs.\ 25\% Interior (1 tok/step) & $+0.003$ [$-$0.004, +0.010] & 0.4478 & $+0.001$ [$-$0.006, +0.009] & 0.6942 \\
    LLaDA: \method{} vs.\ 25\% Interior (1 step) & $+0.036$ [+0.023, +0.050] & \textbf{$<$0.0001} & $+0.021$ [+0.011, +0.032] & \textbf{0.0002} \\
    \method{} vs.\ EOS SFT (1 tok/step) & $+0.002$ [$-$0.005, +0.008] & 0.6234 & $-0.000$ [$-$0.006, +0.006] & 0.9972 \\
    \method{} vs.\ EOS SFT (1 step) & $+0.001$ [$-$0.009, +0.012] & 0.8404 & $-0.001$ [$-$0.009, +0.007] & 0.7674 \\
    \method{} vs.\ Unquoted SFT (1 tok/step) & $+0.024$ [+0.011, +0.037] & \textbf{0.0002} & $+0.010$ [+0.001, +0.019] & \textbf{0.0376} \\
    \method{} vs.\ Unquoted SFT (1 step) & $+0.011$ [$-$0.003, +0.025] & 0.1238 & $+0.006$ [$-$0.004, +0.016] & 0.2544 \\
    \method{} ($N{=}10$) vs.\ Unquoted ($N{=}12$, 1 tok/step) & $+0.007$ [$-$0.003, +0.017] & 0.1900 & $+0.004$ [$-$0.005, +0.013] & 0.3914 \\
    \method{} ($N{=}10$) vs.\ Unquoted ($N{=}12$, 1 step) & $+0.004$ [$-$0.009, +0.017] & 0.5252 & $+0.003$ [$-$0.008, +0.014] & 0.6006 \\
    \method{} ($N{=}20$) vs.\ Unquoted ($N{=}22$, 1 tok/step) & $+0.002$ [$-$0.009, +0.013] & 0.7648 & $-0.001$ [$-$0.009, +0.008] & 0.8458 \\
    \method{} ($N{=}20$) vs.\ Unquoted ($N{=}22$, 1 step) & $+0.004$ [$-$0.010, +0.017] & 0.5872 & $+0.003$ [$-$0.008, +0.013] & 0.6510 \\
    \method{} vs.\ Full-Sequence SFT (1 tok/step) & $+0.019$ [+0.008, +0.030] & \textbf{0.0004} & $+0.014$ [+0.004, +0.024] & \textbf{0.0042} \\
    \method{} vs.\ Full-Sequence SFT (1 step) & $+0.026$ [+0.013, +0.040] & \textbf{0.0002} & $+0.017$ [+0.007, +0.029] & \textbf{0.0012} \\
    \method{} vs.\ Full-Sequence SFT (1 step, $N{=}20$ + span) & $+0.056$ [+0.041, +0.072] & \textbf{$<$0.0001} & $+0.026$ [+0.016, +0.036] & \textbf{$<$0.0001} \\
    \method{} vs.\ Full-Sequence SFT (8 steps, $N{=}20$) & $+0.044$ [+0.029, +0.059] & \textbf{$<$0.0001} & $+0.025$ [+0.014, +0.036] & \textbf{$<$0.0001} \\
    \midrule
    \multicolumn{5}{@{}l}{\textit{Baselines, Buffer Expansion, Backbones, and Contiguous-Span Decoding}} \\
    \method{} (iLLaDA, 1 step $N{=}20$ + span) vs.\ Qwen2.5-7B AR & $-0.016$ [$-$0.034, +0.003] & 0.0896 & $+0.009$ [$-$0.006, +0.023] & 0.2494 \\
    \method{} (iLLaDA, 8 steps $N{=}20$ + span) vs.\ Qwen2.5-7B AR & $-0.004$ [$-$0.021, +0.014] & 0.6964 & $+0.014$ [+0.000, +0.029] & \textbf{0.0472} \\
    \method{} (iLLaDA, 1 step) vs.\ DreamOn SFT & $+0.086$ [+0.060, +0.113] & \textbf{$<$0.0001} & $+0.141$ [+0.117, +0.167] & \textbf{$<$0.0001} \\
    \method{} (iLLaDA): $N{=}20$ vs.\ $N{=}10$ (8 steps) & $+0.016$ [+0.003, +0.029] & \textbf{0.0166} & $-0.000$ [$-$0.007, +0.007] & 0.9896 \\
    \method{} (LLaDA): $N{=}20$ vs.\ $N{=}10$ (8 steps) & $+0.017$ [+0.005, +0.031] & \textbf{0.0070} & $+0.002$ [$-$0.006, +0.010] & 0.5378 \\
    \method{}: iLLaDA vs.\ LLaDA (1 tok/step) & $+0.005$ [$-$0.006, +0.017] & 0.3306 & $+0.006$ [$-$0.004, +0.015] & 0.2280 \\
    \method{}: iLLaDA vs.\ LLaDA (1 step) & $+0.024$ [+0.010, +0.038] & \textbf{0.0010} & $+0.016$ [+0.005, +0.028] & \textbf{0.0060} \\
    \method{} (iLLaDA, 1 step $N{=}10$): + span vs.\ unconst. & $+0.035$ [+0.027, +0.043] & \textbf{$<$0.0001} & $+0.029$ [+0.022, +0.038] & \textbf{$<$0.0001} \\
    \method{} (iLLaDA, 1 step $N{=}20$): + span vs.\ unconst. & $+0.042$ [+0.033, +0.051] & \textbf{$<$0.0001} & $+0.034$ [+0.026, +0.042] & \textbf{$<$0.0001} \\
    \method{} (iLLaDA, 8 steps $N{=}20$): + span vs.\ unconst. & $+0.035$ [+0.026, +0.044] & \textbf{$<$0.0001} & $+0.026$ [+0.019, +0.033] & \textbf{$<$0.0001} \\
    \method{} (LLaDA, 1 step $N{=}10$): + span vs.\ unconst. & $+0.041$ [+0.033, +0.051] & \textbf{$<$0.0001} & $+0.032$ [+0.026, +0.039] & \textbf{$<$0.0001} \\
    \method{} vs.\ 25\% Interior (iLLaDA, 1 step $N{=}10$ + span) & $+0.027$ [+0.016, +0.038] & \textbf{$<$0.0001} & $+0.010$ [+0.003, +0.018] & \textbf{0.0080} \\
    \bottomrule
  \end{tabular*}
  \caption{\textbf{Key sentence-clustered paired bootstrap tests} ($B{=}10{,}000$, two-sided, 397 sentences; unconst.\ = unconstrained). Bold $p$-values denote significance at $\alpha{=}0.05$.}
  \label{tab:app-boot}
\end{table*}

\begin{table}[ht]
  \centering
  \resizebox{\linewidth}{!}{%
  \begin{tabular}{@{}llcc@{}}
    \toprule
    \textbf{Model} & \textbf{Setting} & \textbf{Exact F1} & \textbf{Partial F1} \\
    \midrule
    iLLaDA & Gold (oracle) & 0.804 [.774, .833] & 0.857 [.829, .882] \\
    iLLaDA & Gold $N{=}10$ & 0.008 [.002, .015] & 0.175 [.158, .193] \\
    iLLaDA & Gold $N{=}10$\textsuperscript{*} & 0.365 [.328, .403] & 0.566 [.533, .599] \\
    iLLaDA & Gold $N{=}10$ + joint span & 0.010 [.004, .017] & 0.285 [.267, .303] \\
    iLLaDA & Gold $N{=}10$ + mean span & 0.398 [.363, .433] & 0.546 [.513, .579] \\
    iLLaDA & All roles & 0.001 [.000, .002] & 0.038 [.033, .044] \\
    iLLaDA & All roles\textsuperscript{*} & 0.005 [.001, .010] & 0.042 [.036, .049] \\
    iLLaDA & All roles + copy\textsuperscript{*} & 0.001 [.000, .002] & 0.061 [.056, .067] \\
    iLLaDA & All roles + joint span & 0.003 [.001, .005] & 0.074 [.068, .080] \\
    iLLaDA & Unquoted + copy\textsuperscript{*} & 0.007 [.003, .012] & 0.021 [.015, .028] \\
    iLLaDA & Emp.\ median\textsuperscript{*} & 0.076 [.066, .086] & 0.133 [.121, .145] \\
    iLLaDA & Pruned $\ge$0.5\textsuperscript{*} & 0.258 [.228, .288] & 0.427 [.397, .458] \\
    LLaDA & Gold (oracle) & 0.763 [.731, .795] & 0.814 [.784, .842] \\
    LLaDA & Gold $N{=}10$ & 0.009 [.003, .016] & 0.168 [.151, .185] \\
    LLaDA & Gold $N{=}10$\textsuperscript{*} & 0.380 [.346, .414] & 0.561 [.530, .592] \\
    LLaDA & All roles\textsuperscript{*} & 0.022 [.015, .029] & 0.081 [.072, .090] \\
    LLaDA & All roles + copy\textsuperscript{*} & 0.001 [.000, .003] & 0.071 [.065, .077] \\
    iLLaDA & S$^3$ gold ($N{=}10$, 8s)\textsuperscript{*} & 0.387 [.353, .422] & 0.572 [.543, .601] \\
    iLLaDA & S$^3$ all ($N{=}16$, 16s) & 0.000 [.000, .001] & 0.020 [.016, .025] \\
    iLLaDA & S$^3$ all ($N{=}16$, 16s)\textsuperscript{*} & 0.007 [.003, .013] & 0.049 [.040, .058] \\
    LLaDA1.5 & S$^3$ all ($N{=}16$, 16s) & 0.001 [.000, .002] & 0.066 [.060, .072] \\
    LLaDA1.5 & S$^3$ all ($N{=}16$, 16s)\textsuperscript{*} & 0.007 [.004, .011] & 0.078 [.072, .085] \\
    DreamOn & Gold (var.-len.) & 0.252 [.221, .283] & 0.478 [.448, .507] \\
    DreamOn & All roles (var.-len.) & 0.059 [.051, .068] & 0.123 [.114, .134] \\
    \bottomrule
  \end{tabular}%
  }
  \caption{\textbf{Zero-shot F1 scores with 95\% sentence-clustered CIs} ($n{=}500$). Asterisks mark scores after best-effort cleanup.}
  \label{tab:app-zs-ci}
\end{table}

\paragraph{Training-Set Prior Heuristics.}
As non-parametric baselines that use FrameNet~1.7 training statistics without updating model weights, we evaluated iLLaDA-8B with per-role median token widths (\texttt{Emp.\ median}) and with majority pruning that drops candidate roles occurring in fewer than half of a frame's training examples (\texttt{Pruned $\ge$0.5}; Table~\ref{tab:app-zs-ci}). Matching median widths barely helps because the model still fills every absent role. Majority pruning lowers absent-role false fills to 3.5\% and improves F1 substantially over other zero-shot baselines, but only by hard-coding role presence from training frequencies and discarding rarer roles whenever they appear.

\paragraph{S$^3$ (\texttt{<none>} Scaffolding) Diagnostic Controls.}
To rule out implementation or schedule confounders for S$^3$ \citep{xiong2026dllmctrlgen}, we ran the official \texttt{dLLM-CtrlGen} implementation with its default \texttt{GSAI-ML/LLaDA-1.5} backbone using 16-token slots and 16 unmasking steps. On its reference biography example, LLaDA-1.5 extracts the three present fields and emits repeated \texttt{<none>} across all ten absent fields, confirming that our setup reproduces the method's expected behavior.

On FrameNet~1.7, however, LLaDA-1.5 preserves JSON syntax on 98.2\% of examples yet emits zero pure \texttt{<none>} slots across all 3,961 absent roles, instead copying sentence text into empty fields and collapsing on exact F1 (Table~\ref{tab:app-zs-ci}). This failure persists under S$^3$'s verbatim default prompt, across 1-, 8-, and 16-step schedules on iLLaDA-8B, and in targeted diagnostics on \texttt{Departing} and \texttt{Statement} when matching biography step density, decoding sequentially at 1 token per step, shrinking the schema to four roles, omitting role descriptions, or placing the \texttt{<none>} instruction immediately before the JSON scaffold.

\section{Error Taxonomy, Structural Adherence, DreamOn, and Implementation Details}
\label{app:taxonomy}
\label{app:hyperparams}

\begin{figure*}[t]
  \centering
  \includegraphics[width=0.82\textwidth]{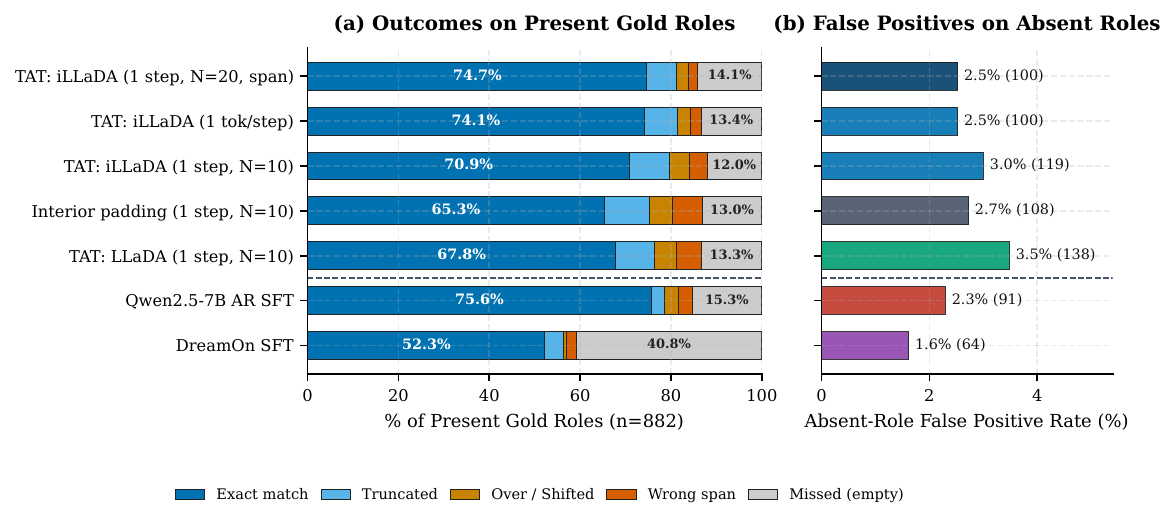}
  \vspace{-6pt}
  \caption{\textbf{Error breakdown on FrameNet~1.7} ($n{=}500$, seed~42). \textbf{(a)}~Present-role outcomes (882 gold roles); \textbf{(b)}~absent-role false fills (3,961 candidate roles).}
  \label{fig:taxonomy}
  \vspace{-4pt}
\end{figure*}

Figure~\ref{fig:taxonomy} and Table~\ref{tab:app-tax} break down prediction outcomes on seed~42 across all 882 present gold roles and 3,961 absent candidate roles. Columns count truncated, over-extended, shifted, disjoint wrong, missed, and spurious spans alongside present-role recall, conditional exact match, and length-stratified exact recall across short, medium, and long spans. On one-step $N{=}10$ decoding, \method{} and 25\% interior padding miss present roles at similar rates, so interior padding mainly degrades span boundaries, not role detection; expanding to $N{=}20$ with contiguous-span decoding eliminates most shifted and disjoint errors and brings conditional exact match close to Qwen2.5-7B.

\paragraph{Structural Adherence Across Tasks.}
Table~\ref{tab:structural-adherence} reports FrameNet~1.7 structural adherence under our strict unescaped JSON parser, which leaves unconstrained slot values unescaped so leaked quotes, newlines, and fabricated keys remain visible. Without template infilling, iLLaDA-8B breaks JSON syntax across parallel schedules (Table~\ref{tab:structural-adherence}) and remains brittle even at intermediate speeds: 8-step block-32 decoding reaches 41.7\% structure validity and 0.514 exact F1, and 4 tokens per step reaches 92.9\% validity and 0.716 exact F1, leaving 1 token per step as the only schedule near full compliance.

For Qwen2.5-7B, we parse the JSON inside its code fence without repairing values or supplying missing keys, evaluating both unconstrained generation and XGrammar (\texttt{xgrammar==0.2.9}) schema-constrained decoding. On zero-shot Qwen2.5-7B, XGrammar enforces 100\% schema compliance at 486\,ms/ex, but forcing absent keys into the output raises absent-role FPR from 13.2\% to 52.3\% and lowers exact F1 from 0.265 to 0.167; on fine-tuned Qwen2.5-7B, it matches unconstrained accuracy at 318\,ms/ex.

Out of domain, under the same unescaped parser, \method{} maintains 100\% adherence across all metrics on factual-claim frames, WikiEvents, and reverse-transfer FrameNet, outperforming unconstrained Full-Sequence SFT, S$^3$, and zero-shot Qwen2.5-7B. On SQuAD~2.0 and WDC-PAVE, unescaped adherence is 99.7\% and 79.9\%, respectively; every single unescaped failure on both datasets is a literal quotation or inch mark (such as \texttt{48"}) copied verbatim from the source text, rising to 100\% after standard JSON string escaping.

\paragraph{DreamOn Initial-Mask Trajectory Diagnostic.}
To understand why fine-tuned DreamOn underperforms despite variable-length editing, we logged per-slot decoding trajectories on 200 development examples (seed~42). Initializing DreamOn with 2 masks per slot empties 99\% of absent slots in about 2 steps per slot, but deletes 24\% of 1--3 word spans and 80\% of spans of 4 or more words, yielding 0.623 exact F1. Raising the initialization to 4 masks per slot cuts deletions of 4+ word spans to 26\%, but drops absent-slot abstention to 60\%, cuts exact F1 in half to 0.307, and increases runtime more than fourfold.

\begin{figure}[ht]
  \centering
  \includegraphics[width=\columnwidth]{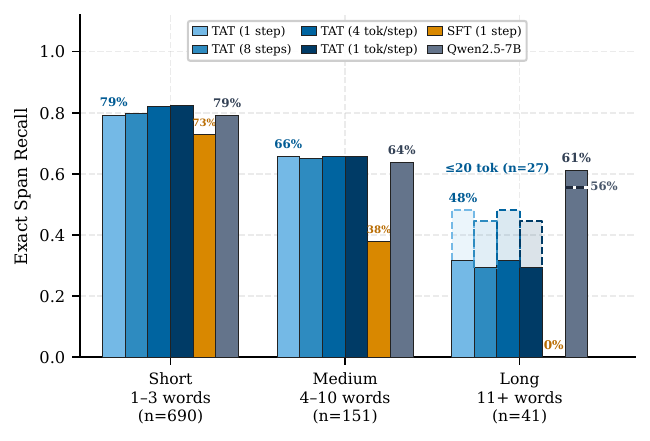}
  \vspace{-8pt}
  \caption{\textbf{Exact recall by gold span length at $N{=}20$} ($n{=}500$, seed~42; \method{} uses contiguous-span decoding). On 11+ word spans ($n{=}41$), dashed overlays exclude the 14 spans exceeding the 20-subword buffer cap ($n{=}27$ fitting spans).}
  \label{fig:ablation}
  \vspace{-4pt}
\end{figure}

\begin{table}[ht]
  \centering
  \resizebox{\linewidth}{!}{%
  \begin{tabular}{lrrr}
    \toprule
    \textbf{Model} & \textbf{SV} $\uparrow$ & \textbf{FC} $\uparrow$ & \textbf{SC} $\uparrow$ \\
    \midrule
    Zero-shot iLLaDA-8B & 21.2 & 19.5 & 21.2 \\
    S$^3$ iLLaDA-8B & 98.6 & 98.5 & 95.6 \\
    S$^3$ LLaDA-1.5 & 98.4 & 98.2 & 96.8 \\
    Non-Infilling iLLaDA-8B (1 step) & 19.6 & 11.5 & 19.3 \\
    Non-Infilling iLLaDA-8B (8 steps) & 53.5 & 48.0 & 51.3 \\
    Non-Infilling iLLaDA-8B (1 tok/step) & 99.9 & 99.8 & 99.5 \\
    Full-Seq SFT iLLaDA-8B & 99.5 & 99.3 & 99.5 \\
    DreamOn-v0-7B & 100.0 & 100.0 & 100.0 \\
    Zero-shot Qwen2.5-7B & 99.8 & 24.3 & 3.4 \\
    Zero-shot Qwen2.5-7B (+ XGrammar) & 100.0 & 100.0 & 100.0 \\
    SFT Qwen2.5-7B (free / + XGrammar) & 100.0 & 100.0 & 100.0 \\
    \rowcolor{rowtint} \method{} iLLaDA-8B & 100.0 & 100.0 & 100.0 \\
    \bottomrule
  \end{tabular}%
  }
  \caption{\textbf{Structural adherence on FrameNet~1.7} (\%, $n{=}500$, strict unescaped JSON parser; 3-seed mean for fine-tuned models).}
  \label{tab:structural-adherence}
\end{table}

\begin{table*}[t]
  \centering
  \resizebox{\linewidth}{!}{%
  \begin{tabular}{@{}lrrrrrrrrrrrr@{}}
    \toprule
    \textbf{Method / Schedule (seed 42)} & \textbf{Exact} & \textbf{Trunc} & \textbf{Over} & \textbf{Shift} & \textbf{Wrong} & \textbf{Miss} & \textbf{Spur} & \textbf{Pres.\ R} & \textbf{Cond.\ Ex} & \textbf{1--3w} & \textbf{4--10w} & \textbf{11+w} \\
    \midrule
    \method{} (iLLaDA, 1 tok/step) & 654 & 64 & 18 & 8 & 20 & 118 & 100 & 0.866 & 0.856 & 0.828 & 0.550 & 0.000 \\
    \method{} (iLLaDA, 8 steps, $N{=}10$) & 634 & 75 & 17 & 15 & 33 & 108 & 105 & 0.878 & 0.819 & 0.804 & 0.523 & 0.000 \\
    \method{} (iLLaDA, 8 steps, $N{=}20$) & 653 & 47 & 21 & 16 & 30 & 115 & 117 & 0.870 & 0.851 & 0.800 & 0.589 & 0.293 \\
    \method{} (iLLaDA, 8 steps, $N{=}20$ + span) & 660 & 49 & 18 & 4 & 21 & 130 & 89 & 0.853 & 0.878 & 0.797 & 0.649 & 0.293 \\
    \method{} (iLLaDA, 1 step, $N{=}10$) & 625 & 77 & 20 & 19 & 35 & 106 & 119 & \best{0.880} & 0.805 & 0.791 & 0.523 & 0.000 \\
    \method{} (iLLaDA, 1 step, $N{=}10$ + span) & 635 & 86 & 19 & 3 & 20 & 119 & 97 & 0.865 & 0.832 & 0.801 & 0.543 & 0.000 \\
    \method{} (iLLaDA, 1 step, $N{=}20$) & 637 & 53 & 22 & 25 & 35 & 110 & 127 & 0.875 & 0.825 & 0.772 & 0.609 & 0.293 \\
    \method{} (iLLaDA, 1 step, $N{=}20$ + span) & 659 & 58 & 20 & 3 & 18 & 124 & 100 & 0.859 & 0.869 & 0.793 & \best{0.656} & 0.317 \\
    \midrule
    25\% Interior (iLLaDA, 1 tok/step) & 633 & 63 & 21 & 10 & 24 & 131 & 85 & 0.851 & 0.843 & 0.803 & 0.523 & 0.000 \\
    25\% Interior (iLLaDA, 1 step) & 576 & 87 & 14 & 31 & 59 & 115 & 108 & 0.870 & 0.751 & 0.748 & 0.397 & 0.000 \\
    25\% Interior (iLLaDA, 1 step + span) & 605 & 101 & 15 & 3 & 26 & 132 & 85 & 0.850 & 0.807 & 0.778 & 0.450 & 0.000 \\
    Full-Sequence SFT (iLLaDA, 1 tok/step) & 629 & 69 & 22 & 9 & 23 & 130 & 101 & 0.853 & 0.836 & 0.800 & 0.510 & 0.000 \\
    Full-Sequence SFT (iLLaDA, 8 steps, $N{=}20$) & 612 & 68 & 17 & 30 & 45 & 110 & 119 & 0.875 & 0.793 & 0.771 & 0.523 & 0.024 \\
    \midrule
    Matched Qwen2.5-7B AR SFT & \best{667} & 26 & 23 & 5 & 26 & 135 & 91 & 0.847 & \best{0.893} & 0.791 & 0.636 & \best{0.610} \\
    DreamOn SFT (baseline) & 461 & 36 & 5 & 0 & 20 & 360 & \best{64} & 0.592 & 0.883 & 0.665 & 0.013 & 0.000 \\
    DreamOn zero-shot (baseline) & 170 & 163 & 141 & 15 & 393 & 0 & 3,961 & 1.000 & 0.193 & 0.243 & 0.007 & 0.024 \\
    \bottomrule
  \end{tabular}%
  }
  \caption{\textbf{Error counts and length-stratified recall on FrameNet~1.7} ($n{=}500$, seed~42). Column definitions appear in Appendix~\ref{app:taxonomy}.}
  \label{tab:app-tax}
\end{table*}

\paragraph{Analytical Forward-Pass FLOPs Accounting.}
Following standard Transformer FLOP accounting \citep{hoffmann2022chinchilla} at 2~FLOPs per multiply-add, a single bidirectional forward pass of sequence length $T$ over a model with $L$ layers, hidden size $d$, SwiGLU width $d_{\text{ff}}$, $n_h$ query heads, $n_{\text{kv}}$ key/value heads, and vocabulary size $V$ requires:
\begin{align*}
  \text{FLOPs}_{\text{bidir}}(T)
  &= 2 T L \!\left(d^2\!\left(2 + 2\tfrac{n_{\text{kv}}}{n_h}\right) + 3d d_{\text{ff}}\right) \\
  &\quad + 4 L T^2 d + 2 T d V.
\end{align*}
For causal KV-cached autoregressive generation with prompt length $P$ and $G$ generated tokens, linear and FFN projections scale with $P{+}G$, causal prefill attention scales with $P^2$, cached decode attention sums over prefix lengths up to $P{+}G$, and the language-model head runs $1{+}G$ times.
We instantiate these equations using each backbone's published architecture configuration. For DreamOn, a $k$-token prediction seeded with 2 masks requires at least $\max(2, 2k{-}2)$ passes, providing a conservative analytical lower bound.

\paragraph{Dataset Span-Length Statistics.}
Across FrameNet~1.7, gold spans are predominantly short: on \texttt{os\_train}, iLLaDA-8B subword spans have a median length of 2 tokens, with 90.5\% fitting within 10 tokens and 97.1\% within 20 tokens (LLaDA-8B is nearly identical). Coverage is similar on \texttt{os\_dev} (87.1\% within 10 tokens and 95.6\% within 20) and slightly higher on \texttt{os\_test} (93.1\% and 98.5\%).

\paragraph{Embedding Isolation Audit.}
To avoid resizing the embedding table, we place \nulltok{} in the first unused vocabulary row (ID~155,121 on iLLaDA-8B and ID~126,349 on LLaDA-8B) and zero out gradients on all other embedding rows during training. Checking checkpoints before and after training confirms zero weight change outside the \nulltok{} row, and likewise outside the \eostok{} row for EOS SFT.

\paragraph{Training Hyperparameters.}
The fixed-width diffusion runs use three epochs on \texttt{os\_train}, effective batch size~16, bf16, and LoRA ($r{=}16$, $\alpha{=}32$) on the attention projections. The training script sets a single standard LoRA learning rate of $2{\times}10^{-4}$ across all models without per-model tuning, including the trainable \nulltok{} embedding row when used. Qwen2.5-7B-Instruct uses the same LoRA rank, scale, learning rate, and epoch count, with a cosine schedule and cross-entropy loss on the assistant JSON output.

\paragraph{Interior-Padding Construction.}
We draw each interior-padding layout once while constructing training targets. When a span has at least two content tokens and spare capacity, we select an interior layout with probability 0.25. We retain the first token at position zero and at least one trailing blank when two or more blanks are available. Interior blanks form one block or are scattered between content tokens with equal probability. Other targets use trailing padding.

\section{Out-of-Domain Fact-Checking Audit, Full Controls, and Per-Frame Breakdown}
\label{app:ood}

\paragraph{Dataset Parsing Audit.}
\citet{arslan2020modeling} release 11 custom fact-checking frame definitions alongside annotated factual claims in \texttt{FactChecks.xml}.
Auditing the raw XML prior to inference revealed five systematic formatting issues that would otherwise corrupt per-sentence evaluation:
\begin{enumerate}[leftmargin=*, itemsep=2pt, topsep=3pt]
  \item In multi-sentence claims, the annotation merger replicated every sentence's annotations onto all sibling sentences in the same paragraph while keeping per-sentence character offsets, creating duplicate sets and out-of-bounds spans. We deduplicate per paragraph and reassign each annotation to its owning sentence via bounds and target matching, dropping empty-FE sets and two unrecoverable alignments.
  \item Identical duplicate role labels within an annotation set are removed.
  \item Inclusive FrameNet XML end offsets are converted to exclusive slices, and adjacent multi-word targets are merged.
  \item Legacy role aliases in \texttt{Comparing\_\allowbreak at\_\allowbreak two\_\allowbreak different\_\allowbreak points\_\allowbreak in\_\allowbreak time} are mapped to their canonical names, and the peripheral role \texttt{Place} is added to \texttt{Ratio}.
  \item Zero-width spaces, tag typos, and an unclosed XML tag in \texttt{Vote.xml} are cleaned.
\end{enumerate}

The cleaned corpus has 2,774 frame annotations across 2,246 unique sentences, 17 frames, and 7,352 gold spans. Every gold span is an exact contiguous word substring, with 87.2\% within 10 iLLaDA-8B subwords and 97.5\% within 20.

\begin{table*}[t]
  \centering
  \resizebox{\linewidth}{!}{%
  \begin{tabular}{lcccccccc}
    \toprule
    \textbf{Model / Decoding (3 seeds, $n{=}2{,}774$)} & \textbf{All E (P)} & \textbf{Seen E} & \textbf{Unseen E (P)} & \textbf{FPR All/U} & \textbf{Pres.\ R} & \textbf{Vote F1/Acc/Mac} & \textbf{OECD F1/Acc} & \textbf{ms/ex} \\
    \midrule
    Zero-Shot iLLaDA (1st $N{=}10$) & .001 (.045) & .000 & .005 (.192) & 100.0/100.0 & 100.0\% & .000/.000/.000 & .003/.002 & 73.6 \\
    Zero-Shot iLLaDA (1st $N{=}10$+sp) & .006 (.124) & .004 & .013 (.285) & 100.0/100.0 & 100.0\% & .005/.004/.004 & .007/.005 & 82.6 \\
    Zero-Shot Qwen2.5-7B AR (s42) & .338 (.500) & .332 & .349 (.573) & 9.7/16.2 & 79.5\% & .587/.814/.450 & .260/.591 & 220.1 \\
    \midrule
    \method{} iLLaDA (1st $N{=}10$) & .498 (.683) & .558 & .400 (.596) & 2.4/5.7 & 81.5\% & .543/.811/.456 & .313/.674 & 72.6 \\
    \method{} iLLaDA (1st $N{=}10$+sp) & .527 (.703) & .588 & .429 (.615) & 2.0/4.8 & 79.0\% & .554/.814/.550 & \best{.347}/\best{.689} & 80.1 \\
    \method{} iLLaDA (1st $N{=}20$) & .555 (.702) & .627 & .437 (.608) & 2.4/5.7 & 81.4\% & .600/.828/.513 & .309/.672 & 82.3 \\
    \rowcolor{rowtint} \textbf{\method{} iLLaDA (1st $N{=}20$+sp)} & .594 (\best{.725}) & .670 & \best{.470} (\best{.628}) & \best{1.9}/4.7 & 78.8\% & .616/.834/.558 & \best{.347}/\best{.689} & 92.5 \\
    \rowcolor{rowtint} \method{} iLLaDA (8st $N{=}20$+sp) & .602 (.722) & .686 & .463 (.612) & 2.0/\best{4.2} & 77.3\% & .620/.838/.573 & .341/.685 & 683.7 \\
    \midrule
    EOS SFT iLLaDA (1st $N{=}10$) & .499 (.679) & .565 & .390 (.577) & 2.2/5.0 & 79.3\% & .552/.808/.488 & .292/.666 & 72.2 \\
    EOS SFT iLLaDA (1st $N{=}20$+sp) & .595 (.724) & .677 & .461 (.619) & \best{1.9}/4.4 & 77.7\% & .625/.833/.565 & .333/.681 & 92.0 \\
    25\% Interior iLLaDA (1st $N{=}10$) & .446 (.651) & .511 & .339 (.542) & 2.2/4.9 & 79.8\% & .497/.795/.368 & .254/.656 & 72.5 \\
    25\% Interior iLLaDA (1st $N{=}20$+sp) & .545 (.701) & .622 & .420 (.591) & \best{1.9}/4.3 & 78.2\% & .599/.830/.537 & .297/.672 & 92.5 \\
    Full-Seq SFT iLLaDA (1st $N{=}10$) & .474 (.666) & .532 & .380 (.587) & 2.4/5.0 & 79.9\% & .515/.802/.486 & .276/.662 & 73.1 \\
    Full-Seq SFT iLLaDA (1st $N{=}20$) & .434 (.625) & .479 & .361 (.567) & 4.7/5.4 & 79.2\% & .508/.796/.433 & .256/.655 & 82.4 \\
    Full-Seq SFT iLLaDA (1st $N{=}20$+sp) & .494 (.678) & .554 & .396 (.596) & \best{1.9}/\best{4.2} & 76.2\% & .524/.804/.462 & .288/.668 & 93.0 \\
    Unquoted SFT iLLaDA (1st $N{=}10$) & .464 (.664) & .530 & .357 (.565) & 2.0/4.7 & 78.9\% & .497/.794/.443 & .263/.657 & 72.2 \\
    Unquoted SFT iLLaDA (1st $N{=}20$) & .539 (.693) & .616 & .413 (.588) & 2.1/4.8 & 79.2\% & .574/.819/.478 & .276/.662 & 82.4 \\
    \midrule
    \method{} LLaDA (1st $N{=}10$) & .466 (.654) & .524 & .369 (.564) & 3.0/6.9 & 80.8\% & .530/.801/.507 & .268/.652 & 196.4 \\
    \method{} LLaDA (1st $N{=}20$+sp) & .574 (.707) & .652 & .446 (.604) & 2.2/4.6 & 78.0\% & \best{.637}/\best{.846}/\best{.642} & .310/.673 & 234.3 \\
    25\% Interior LLaDA (1st $N{=}10$) & .431 (.641) & .481 & .350 (.557) & 2.5/5.9 & 79.3\% & .504/.802/.540 & .240/.645 & 191.8 \\
    25\% Interior LLaDA (1st $N{=}20$) & .451 (.651) & .505 & .361 (.555) & 2.5/5.3 & 79.3\% & .529/.813/.486 & .235/.645 & 225.2 \\
    \midrule
    Matched Qwen2.5-7B AR SFT & \best{.616} (.710) & \best{.707} & .465 (.604) & 2.0/4.3 & 75.2\% & .612/.835/.630 & .335/.681 & 389.7 \\
    \bottomrule
  \end{tabular}%
  }
  \caption{\textbf{Complete out-of-domain 3-seed results on Arslan et al.\ (2020)} ($n{=}2{,}774$: 1,871 seen, 903 unseen; \textbf{E/P}: exact/partial F1; \textbf{FPR All/U}: overall/unseen absent-role FPR in \%; \texttt{Vote}: $n{=}105$; \texttt{OECD}: $n{=}516$; \textbf{Acc/Mac}: ClaimLens per-slot accuracy and macro F1).}
  \label{tab:app-ood-full}
\end{table*}

\paragraph{OOD Controls and Alignment Transfer.}
Table~\ref{tab:app-ood-full} reports full 3-seed out-of-domain results across all fine-tuned controls and backbones. Every diffusion model avoids hallucinating frame-element keys, whereas zero-shot Qwen2.5-7B invents invalid keys on 1.5\% of examples. On a 500-example stratified OOD subset, the parallel-decoding advantage of trailing padding over 25\% interior padding (comparing 1 step against 1 token per step) remains highly significant overall (+5.0 exact F1 points), on seen frames (+4.2 points), and on unseen frames (+6.2 points; all paired $p < 10^{-4}$).

\begin{table}[ht]
  \centering
  \resizebox{\linewidth}{!}{%
  \begin{tabular}{@{}lrrrrr@{}}
    \toprule
    \textbf{Frame (U=Unseen, S=Seen)} & \textbf{$n$} & \textbf{\method{} 1st} & \textbf{\method{} 8st} & \textbf{Qwen AR} & \textbf{ZS Qwen} \\
    \midrule
    \texttt{Conditional\_occurrence} (U) & 159 & .810 & .838 & \best{.865} & .633 \\
    \texttt{Taking\_sides\_consist.} (U) & 3 & \best{.798} & .780 & .718 & .375 \\
    \texttt{Ratio} (U) & 202 & \best{.619} & .602 & .604 & .250 \\
    \texttt{Vote} (U) & 105 & .616 & \best{.620} & .612 & .587 \\
    \texttt{Recurring\_action\_freq.} (U) & 36 & \best{.612} & .586 & .543 & .364 \\
    \texttt{Comparing\_two\_entities} (U) & 127 & .495 & .490 & \best{.501} & .394 \\
    \texttt{Occupy\_rank\_ordinals} (U) & 10 & .281 & .275 & .281 & \best{.312} \\
    \texttt{Comparing\_two\_time\_pts} (U) & 31 & .198 & .172 & \best{.378} & .250 \\
    \texttt{Occupy\_rank\_superl.} (U) & 230 & .165 & .141 & .101 & \best{.229} \\
    \midrule
    \texttt{Occupy\_rank} (S) & 34 & \best{.763} & .760 & .721 & .326 \\
    \texttt{Capability} (S) & 204 & .749 & .757 & \best{.807} & .424 \\
    \texttt{Statement} (S) & 696 & .696 & .708 & \best{.764} & .393 \\
    \texttt{Creating} (S) & 108 & .686 & \best{.692} & .662 & .331 \\
    \texttt{Taking\_sides} (S) & 170 & .670 & \best{.679} & .634 & .383 \\
    \texttt{Causation} (S) & 472 & .655 & .679 & \best{.688} & .253 \\
    \texttt{Cause\_change\_pos.\_sc.} (S) & 93 & .533 & .551 & \best{.581} & .290 \\
    \texttt{Change\_pos.\_on\_scale} (S) & 94 & .528 & \best{.568} & .535 & .133 \\
    \bottomrule
  \end{tabular}%
  }
  \caption{\textbf{Per-frame OOD exact F1 across all 17 factual-claim frames} (\citealp{arslan2020modeling}; 3-seed mean; \method{} uses iLLaDA $N{=}20$ span decoding; long frame names abbreviated).}
  \label{tab:app-ood-frames}
\end{table}

\paragraph{Qualitative OOD Convention Shifts.}
Across the 9 unseen frames (Table~\ref{tab:app-ood-frames}), the sharpest exact-F1 drops come from three annotation-convention differences between FrameNet~1.7 and \citet{arslan2020modeling} shared by both \method{} and fine-tuned Qwen2.5-7B:
\begin{itemize}[leftmargin=*, itemsep=2pt, topsep=3pt]
  \item \textbf{\texttt{Occupy\_rank\_via\_superlatives}:} Gold labels place the subject entity in \texttt{Item} (e.g., \emph{``Oregon''}), the modified noun phrase in \texttt{Dimension} (\emph{``trade-dependent state''}), and the determiner in \texttt{Rank} (\emph{``the most''}). FrameNet-trained models instead follow FrameNet's head-noun convention and exclude the determiner, yielding high token overlap but low exact match.
  \item \textbf{\texttt{Vote}:} Factual-claim guidelines place prepositions such as \emph{``for''} and \emph{``against''} in \texttt{Position}, whereas FrameNet attaches prepositions to the argument noun phrase, so both models fold them into \texttt{Issue} and often omit \texttt{Position}.
  \item \textbf{\texttt{Ratio}:} Both models extract \texttt{Group} and \texttt{Ratio} reliably yet almost always miss \texttt{Criterion}, because nominal targets in FrameNet rarely take the matrix verb phrase as an argument.
\end{itemize}

\section{Cross-Task Evaluation Details}
\label{app:transfer}

\begin{table*}[t]
  \centering
  \resizebox{\linewidth}{!}{%
  \begin{tabular}{lrrrr|rrr|rrrr}
    \toprule
    & \multicolumn{4}{c|}{\textbf{SQuAD~2.0 (Matched 500)}} & \multicolumn{3}{c|}{\textbf{WikiEvents (365)}} & \multicolumn{4}{c}{\textbf{WDC-PAVE (354 Products)}} \\
    \cmidrule(lr){2-5}\cmidrule(lr){6-8}\cmidrule(lr){9-12}
    \textbf{Model / Decoding} & FF $\downarrow$ & FA $\downarrow$ & Pos EM $\uparrow$ & All F1 $\uparrow$ & FF $\downarrow$ & FA $\downarrow$ & Pos EM $\uparrow$ & FF $\downarrow$ & FA $\downarrow$ & Pos EM $\uparrow$ & F1 $\uparrow$ \\
    \midrule
    S$^3$ LLaDA-1.5 (raw, 16s) & 100.0 & 0.0 & 1.2 & 22.3 & 100.0 & 0.0 & 0.0 & 100.0 & 0.0 & 0.3 & 0.2 \\
    S$^3$ LLaDA-1.5 (cleanup\textsuperscript{*}, 16s) & 100.0 & 0.0 & 22.0 & 27.4 & 99.7 & 0.6 & 1.1 & 95.6 & 1.0 & 8.0 & 4.6 \\
    S$^3$ iLLaDA-8B (raw, 16s) & 99.6 & 0.0 & 0.0 & 18.9 & 99.9 & 0.0 & 0.0 & 100.0 & 0.0 & 0.2 & 0.1 \\
    S$^3$ iLLaDA-8B (cleanup\textsuperscript{*}, 16s) & 99.6 & 0.4 & 6.0 & 20.3 & 88.5 & 8.4 & 0.6 & 43.4 & 47.0 & 2.4 & 1.9 \\
    \midrule
    Base iLLaDA (1s, span) & 100.0 & 0.0 & 1.2 & 15.0 & 100.0 & 0.0 & 0.0 & 100.0 & 0.0 & 0.0 & 0.0 \\
    Full-Seq SFT iLLaDA (1s, span, 3-seed) & 62.5 & 13.9 & 28.9 & 49.6 & 5.9 & 58.0 & 11.1 & 1.8 & 49.7 & 37.2 & 48.7 \\
    25\% Interior iLLaDA (1s, span, 3-seed) & 44.5 & 16.0 & 34.9 & 59.1 & 6.3 & 50.8 & 15.4 & 2.7 & 32.3 & 47.7 & 55.6 \\
    \method{} iLLaDA (1s, greedy, 3-seed) & 66.3 & 5.3 & 46.8 & 53.4 & 9.2 & 42.4 & 13.7 & 7.3 & 15.3 & 49.4 & 50.7 \\
    \rowcolor{rowtint} \method{} iLLaDA (1s, span, 3-seed) & 52.8 & 12.9 & 40.7 & 59.1 & 6.5 & 48.5 & 14.7 & 4.2 & 25.7 & 51.7 & 57.4 \\
    Native EOS iLLaDA (1s, span, 3-seed) & 36.7 & 21.7 & 35.7 & 62.7 & 5.8 & 57.2 & 13.0 & 1.5 & 42.8 & 44.0 & 55.2 \\
    \midrule
    Qwen2.5-7B AR (zero-shot) & 6.8 & 43.6 & 43.2 & 71.6 & 59.8 & 21.8 & 12.0 & 6.9 & 15.7 & 64.4 & 66.5 \\
    Qwen2.5-7B AR SFT (3-seed) & 10.5 & 35.5 & 46.3 & 73.3 & 8.4 & 54.4 & 13.0 & 1.1 & 51.4 & 38.2 & 50.8 \\
    \bottomrule
  \end{tabular}%
  }
  \caption{\textbf{Complete forward cross-task comparison against training-free S$^3$ and ablations} (\%, 500 stratified SQuAD~2.0 questions, all 365 WikiEvents mentions, and all 354 WDC-PAVE products; S$^3$: $N{=}16$, 16 steps; ours: 1 step, $N{=}20$; 25\% Interior SQuAD row uses full dev). \textsuperscript{*}After best-effort cleanup.}
  \label{tab:app-transfer-s3}
\end{table*}

\paragraph{Benchmark Splits and Slot Construction.}
SQuAD~2.0 contains 5,945 unanswerable and 5,928 answerable development questions. WikiEvents contains 1,156 empty and 510 filled role slots in the evaluated test events. We merge repeated ontology role names into one slot and count multi-filler roles in the presence evaluation, measuring exact match on the 468 single-filler roles using the provided token offsets. Because the published ontology lacks the subtype \texttt{Contact.\allowbreak RequestCommand.\allowbreak Correspondence}, we use the roles for \texttt{Contact.\allowbreak RequestCommand.\allowbreak Unspecified} on its one test event.

WDC-PAVE (\texttt{wdc\_with\_all\_attributes}; \citealp{baumann2024wdcpave}) contains 354 human-verified test products across five commercial categories and 1,066 disjoint training products with zero ID, cluster, or title overlap. Each test product has 8--20 attributes, totaling 3,156 empty slots and 2,309 filled slots, of which 99.9\% are exact verbatim substrings of the product text.

\paragraph{Abstention Metrics and Statistical Testing.}
We count a prediction as an abstention when every slot position selects that checkpoint's abstention token. Using 10,000-sample paired bootstrap tests clustered by SQuAD article, WikiEvents document, or WDC-PAVE product cluster, \method{}'s false-fill reductions over base iLLaDA and its F1 gains over Full-Sequence SFT are statistically significant across all three benchmarks ($p < 10^{-4}$).

Against FrameNet-trained Qwen2.5-7B SFT, one-step \method{} performs comparably on WikiEvents ($p{=}0.60$) and significantly outperforms it on WDC-PAVE ($+6.5$ F1 points, $p < 10^{-4}$), where FrameNet SFT causes Qwen2.5-7B to over-abstain on present attributes (51.4\% false abstention vs.\ 25.7\% for \method{}). Table~\ref{tab:app-transfer-s3} also shows that unconstrained greedy decoding preserves strong abstention transfer across all three tasks, while contiguous-span decoding further improves F1.

\paragraph{S$^3$ (\texttt{<none>} Scaffolding) Across Transfer Benchmarks.}
Table~\ref{tab:app-transfer-s3} compares S$^3$ \citep{xiong2026dllmctrlgen} using its official implementation on both \texttt{GSAI-ML/LLaDA-1.5} and \texttt{GSAI-ML/iLLaDA-8B-Instruct}, against matched 1-step evaluations of our models on the same 500 balanced SQuAD~2.0 questions, all 365 WikiEvents test mentions, and all 354 WDC-PAVE test products:
\begin{itemize}[leftmargin=*, itemsep=2pt, topsep=3pt]
  \item \textbf{SQuAD~2.0:} LLaDA-1.5 locates many answers after cleanup, confirming that it reads the passage, yet fixed-width padding causes it to inject fabricated JSON keys on 28\% of answerable items and it never emits pure \texttt{<none>} on any unanswerable question, instead writing prose refusals or hallucinated spans.
  \item \textbf{WikiEvents:} S$^3$ repeats its FrameNet failures: LLaDA-1.5 fills empty roles with document summaries; iLLaDA-8B collapses into cross-slot repetition and trigger-tag artifacts.
  \item \textbf{WDC-PAVE:} Neither S$^3$ backbone produces pure \texttt{<none>} on any absent slot, and iLLaDA-8B emits \texttt{<none>} almost as often in present slots as in absent ones, collapsing on exact micro-F1 (Table~\ref{tab:app-transfer-s3}).
\end{itemize}

\paragraph{Reverse Transfer.}
Table~\ref{tab:transfer-reverse} compares two reverse-transfer training mixes evaluated zero-shot on unseen FrameNet~1.7 schemas.
For our primary non-event reverse model in Table~\ref{tab:transfer}, we exclude WikiEvents to avoid leaking event-argument structure and train iLLaDA-8B with \method{} (seed~42, $N{=}10$) on 10,000 random SQuAD~2.0 questions plus $5{\times}$-upsampled WDC-PAVE training products. This checkpoint learns its source domain well, reaching 87.3\% exact micro-F1 greedy on in-domain WDC-PAVE test products. Zero-shot on FrameNet~1.7, it preserves 100\% valid JSON and zero hallucinated keys across greedy and span decoding at both $N{=}10$ and $N{=}20$, matching zero-shot Qwen2.5-7B in one pass ($p{=}0.20$) and significantly outperforming it in 8 steps ($+5.7$ exact F1 points, $p{=}0.0002$).

As an auxiliary comparison that includes event roles, we also trained an identical model on 10,000 SQuAD~2.0 questions plus $3{\times}$-upsampled WikiEvents mentions using $\pm 600$-word trigger windows for long documents, reaching 68.8\% in-domain WikiEvents exact F1. Removing WikiEvents leaves 8-step FrameNet exact F1 nearly unchanged while achieving higher partial F1 (Table~\ref{tab:transfer-reverse}).

\begin{table}[ht]
  \centering
  \resizebox{\linewidth}{!}{%
  \begin{tabular}{lccc}
    \toprule
    \textbf{Model (zero-shot on FrameNet~1.7)} & \textbf{Exact F1 $\uparrow$} & \textbf{Partial F1 $\uparrow$} & \textbf{FPR $\downarrow$} \\
    \midrule
    iLLaDA-8B (zero-shot)\textsuperscript{*} & 0.005 & 0.042 & 97.3\% \\
    iLLaDA-8B + S$^3$\textsuperscript{*} & 0.007 & 0.049 & 41.2\% \\
    Qwen2.5-7B (zero-shot) & 0.265 & 0.388 & 13.2\% \\
    \midrule
    \rowcolor{rowtint} \method{} [SQuAD + WDC-PAVE] (1 step) & 0.284 & 0.411 & 11.4\% \\
    \rowcolor{rowtint} \textbf{\method{} [SQuAD + WDC-PAVE] (8 steps)} & \second{0.321} & \best{0.447} & 7.4\% \\
    \midrule
    \method{} [SQuAD + WikiEvents] (1 step) & 0.316 & 0.410 & \second{2.5\%} \\
    \method{} [SQuAD + WikiEvents] (8 steps) & \best{0.334} & \second{0.419} & \best{1.7\%} \\
    \bottomrule
  \end{tabular}%
  }
  \caption{\textbf{Reverse cross-task transfer to unseen FrameNet~1.7} ($n{=}500$, $N{=}10$ span decoding, seed~42; \textsuperscript{*}after cleanup). Removing WikiEvents isolates non-event abstention transfer.}
  \label{tab:transfer-reverse}
\end{table}

\end{document}